%% file: main.tex
\documentclass[10pt,twocolumn,letterpaper]{article}

\usepackage[preprint]{style}

\input{preamble}

\usepackage{tabularx}

\definecolor{linkblue}{rgb}{0.21,0.49,0.74}
\usepackage[pagebackref,breaklinks,colorlinks,allcolors=linkblue]{hyperref}

\providecommand{\linenumbers}{}
\providecommand{\nolinenumbers}{}
\title{SnapAct: Efficient Visual-Action Memory for Long-Horizon Vision-Language-Action Models}

\author{
    Lufang Chiang\textsuperscript{\rm 1*}\hspace{-1mm},
    Yu-Cheng Lin\textsuperscript{\rm 1*}\hspace{-1mm},
    Kang-Shuo Li\textsuperscript{\rm 1*}\hspace{-1mm}, \\
    Chi-Pin Huang\textsuperscript{\rm 2}\hspace{-1mm},
    Fu-En Yang\textsuperscript{\rm 2}\hspace{-1mm},
    Yu-Chiang Frank Wang\textsuperscript{\rm 2} \\
    \textsuperscript{\rm 1}National Taiwan University \
    \textsuperscript{\rm 2}NVIDIA \\
    \texttt{\small $\{$b12901140,b11901152,b12901004$\}$@ntu.edu.tw}, \
    \texttt{\small frankwang@nvidia.com}
}

\begin{document}
\maketitle
\AddToShipoutPicture*{\AtTextLowerLeft{%
  \put(0,-5){\parbox[t]{\columnwidth}{\footnotesize\rule{0.4\columnwidth}{0.4pt}\\[1.5pt]\hspace*{1.1em}\textsuperscript{*}Equal Contribution}}%
}}
\input{figures/page_plan}
\input{sec/0_abstract}
\input{sec/1_intro}
\input{sec/2_related_works}
\input{sec/3_method}
\input{sec/4_exp}

\input{sec/5_conclusion}

\pagebreak
\clearpage
\section*{LLM Usage Statement}
Large language models (Claude, ChatGPT, Gemini, Grammarly) were used to assist with code writing, implementation, visualization, and writing, including grammar checking. The authors reviewed all LLM-generated text and code, and the LLMs did not contribute to developing the core methods in this research.
{
    \small
    \setlength{\bibsep}{0pt plus 0.5pt}
    \bibliographystyle{ieeenat_fullname}
    \bibliography{reference}
}

\appendix
\renewcommand{\topfraction}{0.90}
\renewcommand{\dbltopfraction}{0.90}
\renewcommand{\textfraction}{0.08}
\renewcommand{\dblfloatpagefraction}{0.85}
\input{sec/X_suppl}

\end{document}

%% file: preamble.tex
\usepackage{colortbl}
\definecolor{ours}{HTML}{EBEBEB}
\definecolor{grpA}{HTML}{DCE9F7}
\definecolor{grpB}{HTML}{FBE8CC}
\definecolor{grpC}{HTML}{E9E1F3}
\definecolor{grpD}{HTML}{DCF0DC}

\usepackage{float}
\usepackage{multirow}
\usepackage{makecell}
\usepackage{algorithm}
\usepackage{algorithmic}

\usepackage{afterpage}
\makeatletter
\newcommand{\onpage}[3]{%
  \ifnum\numexpr 2*\value{page}\if@firstcolumn\else+1\fi\relax<\numexpr 2*#1+#2-1\relax
    \afterpage{\onpage{#1}{#2}{#3}}%
  \else
    #3%
  \fi}
\makeatother

\newcommand{\longlastline}{\parfillskip=0pt plus 0.25\columnwidth\relax}

%% file: figures/page_plan.tex
\onpage{4}{1}{\input{tables/libero_mem_table}   %
              \input{tables/robomme_table}}     %
\onpage{5}{1}{\input{figures/efficiency}}       %
\onpage{6}{1}{\input{figures/frames}\input{figures/analysis}\input{figures/rollout}}   %

%% file: tables/libero_mem_table.tex
\begin{table*}[t]
\centering
\caption{\textbf{Quantitative comparison of memory modules on LIBERO-Mem~\citep{chung2026rethinking}.} We report the success rate (\%) of each task.}
\label{table:libero_mem}
\resizebox{\textwidth}{!}{
\setlength{\aboverulesep}{0pt}\setlength{\belowrulesep}{0pt}\renewcommand{\arraystretch}{1.3}
\begin{tabular}{@{} l cc cccc cc cc >{\columncolor{ours}}c}
\toprule
\multirow{2}{*}{Method} & \multicolumn{2}{c}{\cellcolor{grpA}Single} & \multicolumn{4}{c}{\cellcolor{grpB}Repeat} & \multicolumn{2}{c}{\cellcolor{grpC}Rearrange} & \multicolumn{2}{c}{\cellcolor{grpD}Occluded} & \\
\noalign{\vskip-0.05em}\cmidrule[0.05em](lr){2-3}\cmidrule[0.05em](lr){4-7}\cmidrule[0.05em](lr){8-9}\cmidrule[0.05em](lr){10-11}
& \cellcolor{grpA}Bowl & \cellcolor{grpA}Bottle & \cellcolor{grpB}Bowl $\times$3 & \cellcolor{grpB}Bottle $\times$3 & \cellcolor{grpB}Bowl $\times$5 & \cellcolor{grpB}Bowl $\times$7 & \cellcolor{grpC}Swap & \cellcolor{grpC}Rotate & \cellcolor{grpD}Filled basket & \cellcolor{grpD}Empty basket & \multirow{-2}{*}{Avg.} \\
\midrule
SmolVLA~\citep{shukor2025smolvla} & 28.3 & 23.3 & 6.7 & 10.0 & 8.3 & 5.0 & 0.0 & 0.0 & 78.3 & 66.7 & 22.7 \\
\quad + CAMP~\citep{wang2026camp} & 38.3 & 13.3 & 50.0 & 15.0 & 15.0 & 5.0 & 1.7 & 0.0 & 86.7 & 73.3 & 29.8 \\
\quad + HAMLET~\citep{koo2026hamlet} & 68.3 & 28.3 & 40.0 & 18.3 & 18.3 & 28.3 & 1.7 & 0.0 & 71.7 & 76.7 & 35.2 \\
\quad + FrameSamp~\citep{dai2026robomme} & 51.7 & 13.3 & 75.0 & 13.3 & 23.3 & 33.3 & 0.0 & 1.7 & 86.7 & 86.7 & 38.5 \\
\cmidrule(l){1-12}
\quad + \textbf{SnapAct (Ours)} & 65.0 & 30.0 & 66.7 & 28.3 & 38.3 & 41.7 & 1.7 & 0.0 & 93.3 & 75.0 & \textbf{44.0} \\
\bottomrule
\end{tabular}
}
\end{table*}

%% file: tables/robomme_table.tex
\begin{table*}[t]
\centering
\caption{\textbf{Quantitative comparison of memory modules on RoboMME~\citep{dai2026robomme}.} We report the success rate (\%) for all sixteen tasks (T1–T16).}
\label{table:robomme}
\resizebox{\textwidth}{!}{
\setlength{\aboverulesep}{0pt}\setlength{\belowrulesep}{0pt}\renewcommand{\arraystretch}{1.3}
\begin{tabular}{@{} l cccc cccc cccc cccc >{\columncolor{ours}}c}
\toprule
\multirow{2}{*}{Method} & \multicolumn{4}{c}{\cellcolor{grpA}Counting} & \multicolumn{4}{c}{\cellcolor{grpB}Permanence} & \multicolumn{4}{c}{\cellcolor{grpC}Reference} & \multicolumn{4}{c}{\cellcolor{grpD}Imitation} & \\
\noalign{\vskip-\cmidrulewidth}\cmidrule(lr){2-5}\cmidrule(lr){6-9}\cmidrule(lr){10-13}\cmidrule(lr){14-17}
& \cellcolor{grpA}T1 & \cellcolor{grpA}T2 & \cellcolor{grpA}T3 & \cellcolor{grpA}T4 & \cellcolor{grpB}T5 & \cellcolor{grpB}T6 & \cellcolor{grpB}T7 & \cellcolor{grpB}T8 & \cellcolor{grpC}T9 & \cellcolor{grpC}T10 & \cellcolor{grpC}T11 & \cellcolor{grpC}T12 & \cellcolor{grpD}T13 & \cellcolor{grpD}T14 & \cellcolor{grpD}T15 & \cellcolor{grpD}T16 & \multirow{-2}{*}{Avg.} \\
\midrule
SmolVLA~\citep{shukor2025smolvla} & 4.0 & 6.0 & 4.0 & 2.0 & 2.0 & 14.0 & 14.0 & 2.0 & 4.0 & 0.0 & 14.0 & 18.0 & 2.0 & 0.0 & 2.0 & 0.0 & 5.5 \\
\quad + CAMP~\citep{wang2026camp} & 4.0 & 2.0 & 0.0 & 6.0 & 4.0 & 10.0 & 8.0 & 12.0 & 10.0 & 2.0 & 6.0 & 16.0 & 10.0 & 0.0 & 4.0 & 6.0 & 6.3 \\
\quad + HAMLET~\citep{koo2026hamlet} & 4.0 & 14.0 & 2.0 & 10.0 & 8.0 & 8.0 & 8.0 & 2.0 & 6.0 & 0.0 & 16.0 & 12.0 & 24.0 & 0.0 & 4.0 & 6.0 & 7.8 \\
\quad + FrameSamp~\citep{dai2026robomme} & 0.0 & 16.0 & 2.0 & 18.0 & 12.0 & 10.0 & 10.0 & 4.0 & 12.0 & 18.0 & 26.0 & 16.0 & 18.0 & 10.0 & 16.0 & 20.0 & 13.0 \\
\cmidrule(l){1-18}
\quad + \textbf{SnapAct (Ours)} & 4.0 & 4.0 & 0.0 & 20.0 & 14.0 & 16.0 & 10.0 & 2.0 & 8.0 & 14.0 & 44.0 & 22.0 & 32.0 & 38.0 & 8.0 & 64.0 & \textbf{18.8} \\
\bottomrule
\end{tabular}
}
\end{table*}

%% file: figures/efficiency.tex
\begin{figure*}[t]
  \centering
  \includegraphics[width=\textwidth]{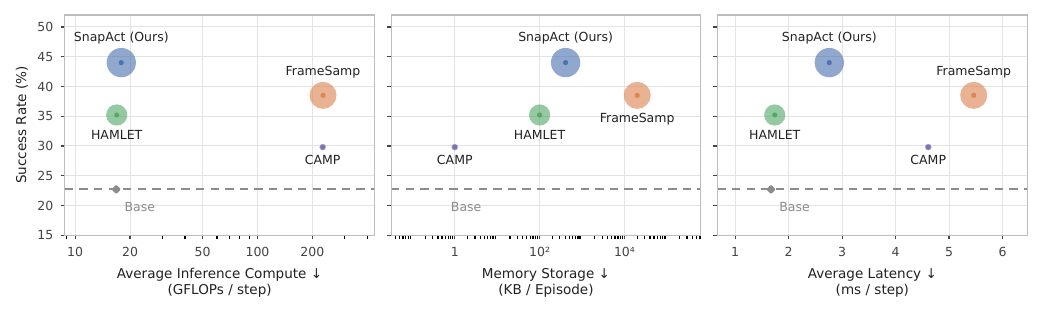}
  \caption{\textbf{Efficiency of memory modules on LIBERO-Mem.} Bubble size indicates memory parameters. SnapAct attains the highest success rate with near-base computation and is cheaper than the strongest baseline FrameSamp, with 12.8$\times$ less computation and 49$\times$ less storage. Like SnapAct, HAMLET adds little cost to the base policy, but it remembers only past observations, with an 8.8\% lower success rate. CAMP keeps only a recurrent state but encodes every frame between policy calls, taking 12.7$\times$ more computation than SnapAct.}
  \label{fig:efficiency}
\end{figure*}

%% file: figures/frames.tex
\begin{figure}[t]
  \centering
  \includegraphics[width=\columnwidth]{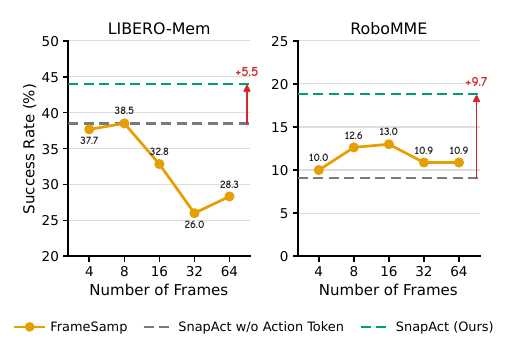}
  \caption{\textbf{Quantitative comparison with FrameSamp.} SnapAct outperforms FrameSamp regardless of the number of frames, and the action token further improves over visual anchors alone.}
  \label{fig:frames}
\end{figure}

%% file: figures/analysis.tex
\begin{figure}[t]
  \centering
  \includegraphics[width=\columnwidth]{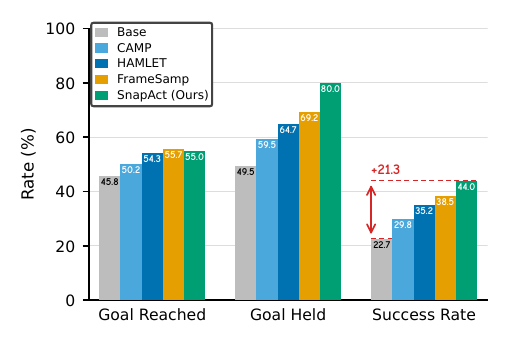}
  \caption{\textbf{Goal achievement on LIBERO-Mem.} Goal Reached denotes the ratio of episodes that achieve the goal, and Goal Held denotes the proportion of those episodes that keep it until the end.}
  \label{fig:goal}
\end{figure}

%% file: figures/rollout.tex
\begin{figure*}[t]
  \centering
  \includegraphics[width=\textwidth]
  {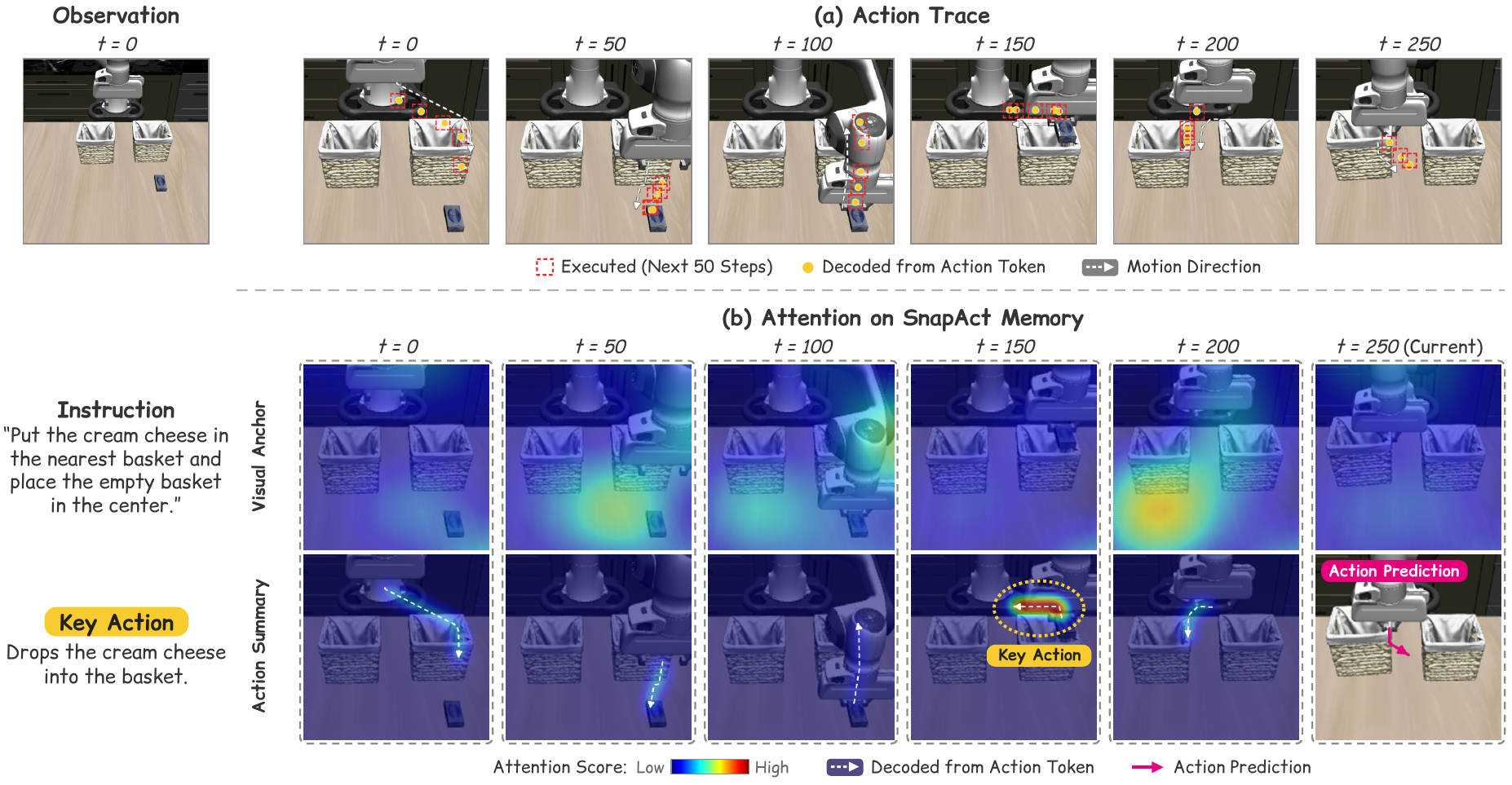}
  \caption{\textbf{Decodable and retrievable action tokens on LIBERO-Mem.} (a) Decoding each memory action token via $\mathcal{D}_{\psi}$ reconstructs the robot's executed trajectory, verifying the learned tokens preserve fine-grained motion history. (b) At $t=250$, the action expert attends most to the action token at $t=150$ capturing the key action of dropping the cheese into the nearest basket and recalls completed sub-tasks.}
  \label{fig:rollout}
\end{figure*}

%% file: sec/0_abstract.tex
\begin{abstract}
Long-horizon memory-dependent manipulation requires Vision-Language-Action (VLA) models to remember past observations and executed actions.
While existing methods attach a memory module to maintain visual history, adding more frames to their memory state increases computation and storage overhead without necessarily improving performance, and visual history alone does not record what the robot has done.
In this paper, we propose SnapAct, an efficient VLA memory framework that achieves a lightweight and informative memory via visual-action tokens. 
SnapAct takes a snapshot as a visual anchor at each policy call, and trains a self-supervised action module to summarize the actions executed between these anchors into a token through reconstruction. 
These visual-action tokens enable memory-enhanced policy learning, turning the VLA into a history-aware policy conditioned on what it saw and did before. 
Extensive experiments on two long-horizon memory benchmarks demonstrate that SnapAct achieves strong performance with up to $12.8\times$ less computation and $49\times$ less storage than state-of-the-art memories. 
Its memory further helps the policy imitate demonstrated motions in an action-native manner, while each action token can be decoded back into robot actions, keeping every past moment retrievable.
\par\vspace{2pt}\noindent
Project Page: \textnormal{\href{https://lexvvcy.github.io/SnapAct/}{\textcolor{Magenta}{https://lexvvcy.github.io/SnapAct/}}}
\end{abstract}

%% file: sec/1_intro.tex
\section{Introduction}
\label{sec:intro}

Vision-Language-Action (VLA) models~\citep{brohan2023rt,kim2024openvla,bjorck2025gr00t,shukor2025smolvla,sun2025geovla,wu2026pragmatic} have recently achieved impressive progress in robotic manipulation by leveraging large-scale pretrained vision-language models (VLMs) and diverse robot demonstrations collected across multiple embodiments~\citep{o2024open,khazatsky2024droid,walke2023bridgedata}. These models primarily predict actions from current observations and language instructions and perform well on tasks requiring only information from the present scene.
However, non-Markovian tasks require the robot to recall what it has seen and what it has done, such as counting repeated actions or locating an occluded object~\citep{chung2026rethinking,dai2026robomme}.
Since re-training the entire VLA for such tasks is computationally expensive~\citep{koo2026hamlet}, recent works attach a memory module to a pretrained VLA~\citep{qu2026dual,shi2026memoryvla,koo2026hamlet}.
Despite their effectiveness, keeping more of the history increases the computation and storage of these memory modules~\citep{jang2025contextvla}, yet longer context does not necessarily improve the policy~\citep{torne2025learning}.
Keeping only the most recent frames avoids this cost but forgets the earlier frames that the task relies on~\citep{torne2025learning,sridhar2026memer}.\looseness=-1

\input{figures/teaser}
Beyond deciding which historical information to keep or discard, an effective VLA memory preserving history context should satisfy two desirable properties: \textit{lightweight} and \textit{informative}.
Lightweight indicates that the memory adds little cost to the pretrained VLA.
It should neither introduce an additional VLM nor re-train the whole VLA, and its computation and storage should stay low as the episode grows.
Informative requires the memory to preserve both what the robot has seen and what it has done~\citep{chung2026rethinking} in a retrievable form.
For instance, when a robot is asked to place a bowl back on a plate five times, every placement ends in the same scene, so the number of completed placements is not visible in any single frame.
The memory should therefore record each placement and let the policy revisit it.

Although existing memory modules show promising results, most of them are not specifically designed to satisfy both properties.
For example, MemER~\citep{sridhar2026memer} and MEM~\citep{torne2026mem} rely on an additional or fine-tuned VLM to decide what to preserve, which adds the cost of training and running another large model.
FrameSamp~\citep{dai2026robomme}, on the other hand, avoids an additional VLM but encodes and stores every past frame, so its storage grows with the episode.
In contrast, HAMLET~\citep{koo2026hamlet} keeps its memory compact by summarizing each observation into a few moment tokens.
However, like the methods above, it remembers only past observations, missing what the robot has done between the frames it keeps.
CAMP~\citep{wang2026camp} does record executed actions, but it encodes every frame and folds the history into one recurrent state, so no specific moment can be individually retrieved.
As a result, keeping a VLA memory lightweight while retaining what the robot has seen and done in a retrievable form remains a crucial challenge.

In this paper, we propose \textit{SnapAct}, an efficient visual-action memory framework for long-horizon manipulation.
As depicted in Fig.~\ref{fig:teaser}, unlike prior memories that store every past frame or compress the history into latent states, SnapAct keeps, for each action chunk, a snapshot of the current observation as a visual anchor and an action token summarizing the executed actions.
The visual anchor reuses the observation features already encoded at each policy call, so no frame between two calls needs to be encoded.
However, visual anchors alone do not record what the robot did between two snapshots.
We introduce a self-supervised action module to summarize the executed actions within each chunk into a single token that can be decoded back through action reconstruction, which makes the memory \textit{informative} about what the robot has done.
The action expert of a pretrained VLA then reads this memory through memory attention.
SnapAct remains \textit{lightweight}, since each chunk adds only one action token beyond the reused anchor, the VLM stays frozen, and no additional VLM is introduced.
The paired visual-action tokens thus let the policy look back at what it saw and did at a specific past moment.

Our main contributions are as follows:
\begin{itemize}
    \item We propose \textit{SnapAct}, a lightweight visual-action memory framework that turns the interaction history of a pretrained VLA into token-based memory, keeping its VLM frozen without adding any other large model.
    \item We introduce visual anchors that reuse the frame encoded at each policy call, which keep the storage and computation of the memory near the base policy.
    \item We introduce a self-supervised action chunk summary that makes the memory informative, recording what the robot has done between anchors via chunk reconstruction.
    \item We achieve up to $12.8\times$ less computation and $49\times$ less storage than state-of-the-art memories, while maintaining strong performance on memory-dependent benchmarks.
\end{itemize}

%% file: figures/teaser.tex
\begin{figure}[t]
\centering
\includegraphics[width=\linewidth]{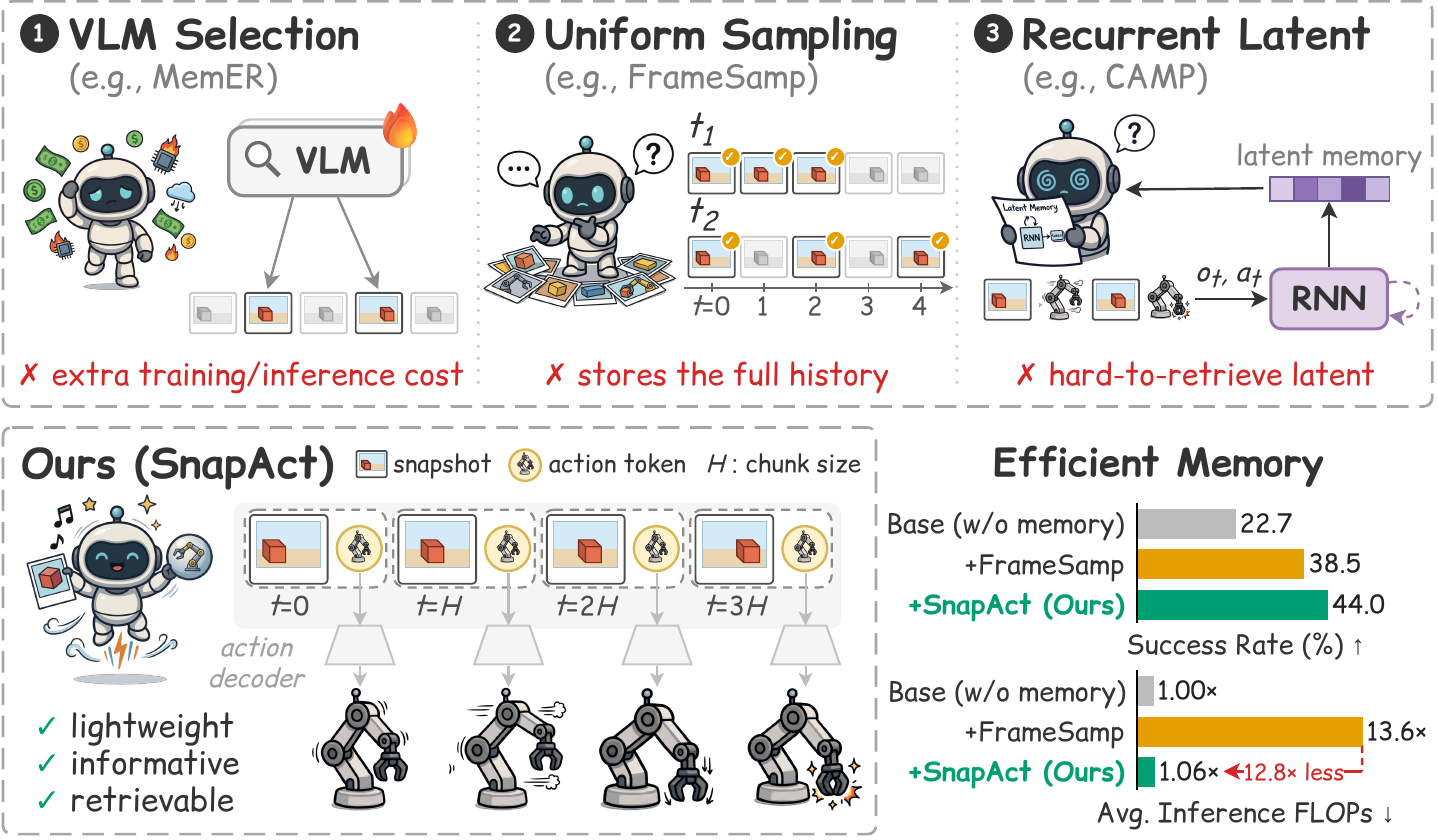}
\caption{\textbf{Overview of SnapAct.} Previous memory VLAs select frames with an additional VLM, keep the full history, or maintain a recurrent latent. SnapAct summarizes the robot's motion between visual anchors into action tokens, achieving 12.8$\times$ less computation than FrameSamp~\citep{dai2026robomme} with improved performance.}
\label{fig:teaser}
\end{figure}

%% file: sec/2_related_works.tex
\section{Related Works}
\label{sec:related_works}
\input{figures/main_figure}

\subsection{Vision-Language-Action (VLA) Models}
\paragraph{Foundation VLAs.}
Vision-Language-Action (VLA) models~\citep{brohan2023rt,kim2024openvla,black2024pi_0,intelligence2025pi05,bjorck2025gr00t,shukor2025smolvla,zheng2026xvla} have emerged as a promising paradigm for generalist robot policies by adapting pretrained VLMs to large-scale demonstrations collected across embodiments~\citep{o2024open,khazatsky2024droid,walke2023bridgedata}.
Works such as RT-2~\citep{brohan2023rt} and OpenVLA~\citep{kim2024openvla} decode actions as discrete tokens, while $\pi_0$~\citep{black2024pi_0}, $\pi_{0.5}$~\citep{intelligence2025pi05}, GR00T~N1~\citep{bjorck2025gr00t}, SmolVLA~\citep{shukor2025smolvla}, and X-VLA~\citep{zheng2026xvla} attach an action expert that generates continuous action chunks with flow matching.
Despite success on routine manipulation, these models predict actions from the current observation alone, and thus struggle on the non-Markovian tasks posed by recent memory benchmarks~\citep{fang2025sam2act,cherepanov2026mikasa,chung2026rethinking,dai2026robomme}, where the current frame is ambiguous, such as when an object is occluded, a step has already been completed, or an earlier cue must be recalled.

\paragraph{Memory-Augmented VLAs.}
To overcome this limitation, recent works equip VLAs with memory of past observations.
One line of work conditions the policy on a short window of recent frames: Octo~\citep{team2024octo} stacks a few past observations, ContextVLA~\citep{jang2025contextvla} compresses them into a single context token, and CronusVLA~\citep{li2025cronusvla} aggregates multi-frame features after single-frame pretraining.
To reach longer horizons, other works select what the policy receives: MemER~\citep{sridhar2026memer} fine-tunes a high-level VLM to retrieve keyframes, MEM~\citep{torne2026mem} and HeLM~\citep{kim2026helm} keep long-term history as language summaries, MindExplore~\citep{li2025mindexplore} links reasoning and acting through a memory module, SimpleMemVLA~\citep{yin2026simplememvla} feeds timestamped video history directly into the VLM, and FrameSamp~\citep{dai2026robomme} keeps every past frame and uniformly samples a fixed number of them at an interval that grows with the episode length.
Another line encodes observations into compact latent memory: SAM2Act+~\citep{fang2025sam2act} and MemoryVLA~\citep{shi2026memoryvla} maintain memory banks of visual features, HAMLET~\citep{koo2026hamlet} summarizes each observation through the VLM into learnable moment tokens and aggregates them with a lightweight memory module to make a pretrained VLA history-aware, and Embodied-SlotSSM~\citep{chung2026rethinking} tracks object-centric slots with a state-space model.

\subsection{Action History in Robot Policies}\label{ssec:rw_action}
Beyond observations, several VLAs and visuomotor policies exploit the history of actions~\citep{torne2025learning,yang2026temporalflow,bu2025univla,sun2026ltm,na2026evomem}, which we discuss further in the supplementary material.
Closest to our work are memories that store the executed actions themselves.   CAMP~\citep{wang2026camp} compresses executed actions together with observations into one recurrent latent state, MemBodied~\citep{pala2026membodied} writes interactions across policy calls into a fixed-size associative state, and ActMem-VLA~\citep{zhao2026actmem} encodes the executed-action history with a recurrent state-space module to steer a frozen VLA.
These methods thereby fold the interaction history into a fixed-size state rather than keeping individual frames or action segments.
In contrast, SnapAct keeps one entry per executed chunk, pairing its visual anchor with a self-supervised action chunk summary.

%% file: figures/main_figure.tex
\begin{figure*}[t]
  \centering
  \includegraphics[width=\textwidth]{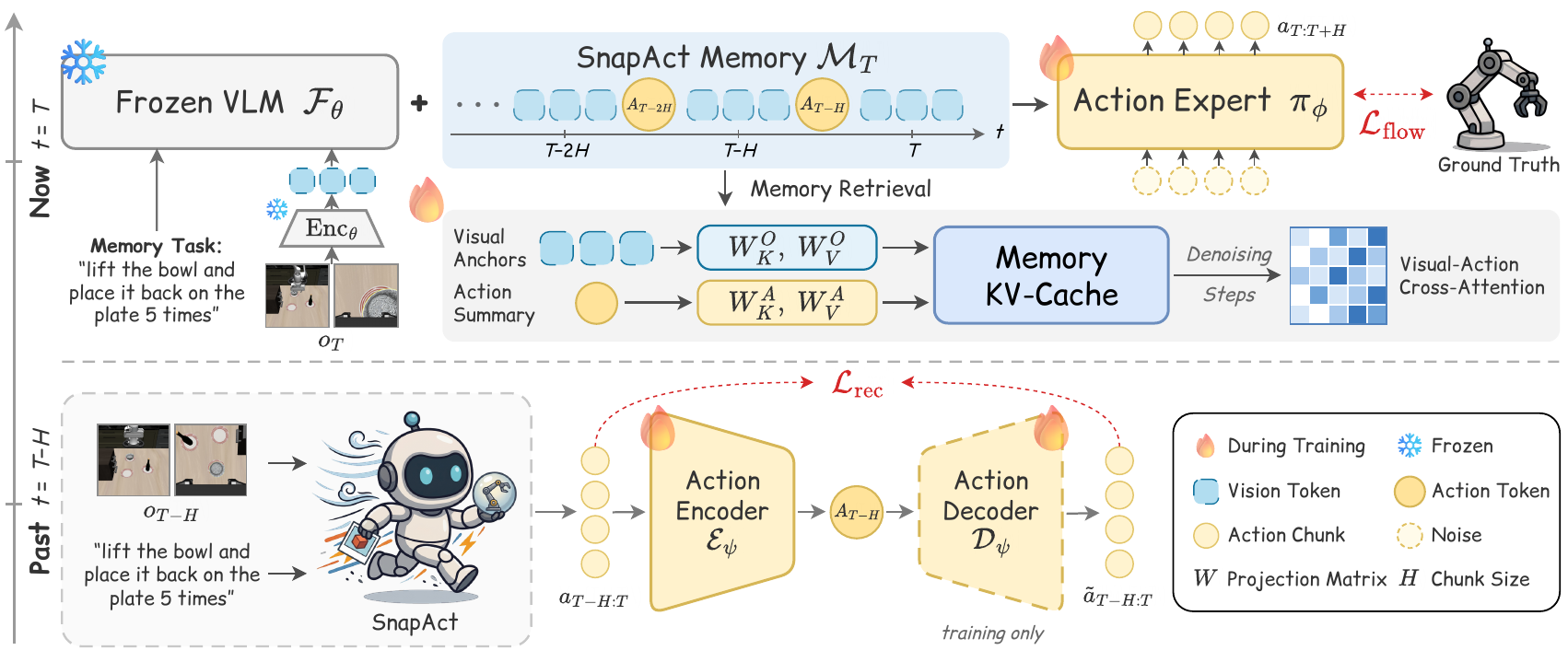}
  \caption{\textbf{Overview of SnapAct.} Given the current observation $o_T$ and the past executed action chunk $a_{T-H:T}$, SnapAct maintains a memory $\mathcal{M}_T$ of the interaction history in an efficient form. By taking snapshots as visual anchors and summarizing the action chunk as a token via self-supervised learning, SnapAct guides action generation via visual-action cross-attention in the Action Expert $\pi_\phi$. Memory-Enhanced Policy Learning trains the Action Encoder $\mathcal{E}_\psi$ and Decoder $\mathcal{D}_\psi$ with $\mathcal{L}_{\text{rec}}$ to summarize what the robot did between visual anchors, and the memory attention with the Action Expert by imitation learning with $\mathcal{L}_{\text{flow}}$, while keeping the VLM $\mathcal{F}_\theta$ frozen.}
  \label{fig:main}
\end{figure*}

%% file: sec/3_method.tex
\section{Method}
\label{sec:method}

\subsection{Problem Formulation}\label{ssec:formulation}
We first define the setting and notations.
At the $i$-th policy call and timestep $t = iH$, given a language instruction $l$ and the current observation $o_t$, the model generates an action chunk $a_{iH:(i+1)H}$ of $H$ continuous control vectors (\eg, 7-DOF end-effector commands or 8-DOF joint targets), which is executed before the next policy call at $(i+1)H$.
However, in memory-dependent tasks, each action depends not only on $o_t$ but also on the interaction history before the timestep $t$. 
The goal is to design a VLA memory framework for these tasks that is both lightweight and informative.

To address this problem, we propose \textit{SnapAct} (\cref{fig:main}), an efficient visual-action memory module that summarizes the interaction history into compact tokens.
We build on a pretrained VLA, where a frozen VLM $\mathcal{F}_\theta$ encodes $(o_t, l)$ and an action expert $\pi_\phi$ generates the action chunks with history tokens.
The history tokens consist of pairs of visual anchors and action summary tokens, where each memory entry combines the visual anchor tokens of the frame at a policy call with an action summary token of the chunk executed (Sec.~\ref{ssec:memory}), and this memory subsequently guides $\pi_\phi$ through visual-action cross-attention (Sec.~\ref{ssec:policy}).
By storing such pairs rather than every past frame, SnapAct keeps the memory lightweight and informative.

\subsection{Visual-Action Token Memory}\label{ssec:memory}
Keeping every past frame makes the memory grow with the episode~\citep{dai2026robomme}, since each frame has to be encoded and stored. To enable a lightweight memory with an explicit design for long-horizon memory-dependent tasks, we instead aim to keep the observation encoded at each policy call. 
\\ \\
\noindent \textbf{Fixed-Sampling Rate Visual Anchors.}\label{par:anchors}
For the $i$-th policy call, the current frame $o_{iH}$ has been encoded by the frozen VLM. We take its visual tokens $\mathrm{Enc}_\theta(o_{iH})$ as the visual anchor $O_{iH}$ without encoding the frames between $o_{iH}$ and $o_{(i+1)H}$, avoiding additional visual encoding costs.
As a result, the storage and the per-step computation of the memory stay close to those of the base policy (\cref{fig:teaser}). 
\\ \\
\noindent \textbf{Self-Supervised Action Summary Token.}\label{par:summary}
While the visual anchors keep the memory lightweight, simply storing them is not informative about what the robot did between two policy calls.
For example, when the robot places an object and moves back within a chunk, the visual anchors do not capture this interaction history. To address this, we summarize the executed action chunk to represent the information between two adjacent visual anchors.
The actions $a_{iH:(i+1)H}$ that the policy executed are a complete record of what happened between two visual anchors.
We therefore use an action encoder $\mathcal{E}_\psi$ to summarize the $H$ executed actions within each chunk into a single action summary token $A_{iH} = \mathcal{E}_\psi(a_{iH:(i+1)H})$.

We train the summary token through self-reconstruction using an attention-based autoencoder with a learnable query, to preserve information from the executed action chunk.
The decoder $\mathcal{D}_\psi$ with $H$ learned queries rebuilds the chunk from the token, $\tilde{a}_{iH:(i+1)H} = \mathcal{D}_\psi(A_{iH})$, and we minimize the reconstruction loss
\begin{align}
    \mathcal{L}_{\text{rec}} = \| \tilde{a}_{iH:(i+1)H} - a_{iH:(i+1)H} \|_2^2.
    \label{eq:rec}
\end{align}
Unlike CAMP~\citep{wang2026camp}, which compresses the whole history into a recurrent state, the action summary token represents one executed chunk and is paired with the visual anchor from the same policy call. This helps the policy to look back at a specific moment and at what was done there.
Each memory entry thus pairs the visual anchor of a policy call with the action summary token of the chunk executed. At timestep $t=iH$, the memory keeps the latest $N$ pairs as:
\begin{align}
    \mathcal{M}_{t} = \{(O_{jH}, A_{jH})\}_{j=\max(0,\,i-N)}^{i-1} \cup \{O_{iH}\}.
    \label{eq:memory}
\end{align}
Therefore, our memory explicitly stores the interaction history, making it informative and retrievable by the policy.

\subsection{Memory-Enhanced Policy Learning}\label{ssec:policy}
With the visual-action token memory, our goal is to let the action expert $\pi_\phi$ recall what the robot has seen and done when generating actions. Specifically, the action expert generates each action chunk $a_{iH:(i+1)H}$ conditioned on the memory $\mathcal{M}_{iH}$ (Eq.~\ref{eq:memory}), the language instruction $l$ and the current observation $o_{iH}$,
\begin{align*}
    a_{iH:(i+1)H} \sim \pi_\phi(\cdot \mid \mathcal{F}_\theta(o_{iH}, l), \mathcal{M}_{iH}).
\end{align*}
We extend the memory-as-modulator (Modul) design of RoboMME~\citep{dai2026robomme} for the action expert to read both visual anchors and action summary tokens in $\mathcal{M}_{iH}$ through cross-attention. As depicted in \cref{fig:main}, we use action features as queries, and visual anchors and action summaries as keys and values. At each layer $\ell$, the action features $h_i^\ell$ are projected into queries $Q_i^\ell=h_i^\ell W_Q^\ell$, where $W_Q^\ell$ is the query projection matrix. For the memory entries in $\mathcal{M}_{iH}$, each pair $(O_{jH}, A_{jH})$ shares the time embedding of timestep $jH$ and uses separate key and value projections:
\begin{align*}
K_{jH}^{O,\ell} &= O_{jH}W_K^{O,\ell}, \qquad
V_{jH}^{O,\ell} = O_{jH}W_V^{O,\ell}, \\
K_{jH}^{A,\ell} &= A_{jH}W_K^{A,\ell}, \qquad
V_{jH}^{A,\ell} = A_{jH}W_V^{A,\ell},
\end{align*}
where $W_K^{O,\ell}, W_V^{O,\ell}$ and $W_K^{A,\ell}, W_V^{A,\ell}$ are the key and value projection matrices of the visual anchors and the action summary tokens, respectively, and the resulting keys and values are then concatenated with $K_{iH}^{O,\ell}$ and $V_{iH}^{O,\ell}$ of the current visual anchor $O_{iH}$ to form $K_i^\ell$ and $V_i^\ell$. For this memory sequence, we apply rotary position embeddings (RoPE)~\citep{su2021roformer} to encode its positional order, and then use cross-attention~\citep{vaswani2017attention} to aggregate the memory values as:
\begin{align*}
c_i^\ell
= \mathrm{Softmax}(Q_i^\ell(K_i^\ell)^\top / \sqrt{d_k})V_i^\ell,
\end{align*}
where $d_k$ is the key dimension. We modulate the root mean square normalization $(\mathrm{RMSNorm})$~\citep{zhang2019root} hidden states using the memory-conditioned scale and shift parameters as:
\begin{align}
(\gamma_i^\ell, \beta_i^\ell)
&= g^\ell(c_i^\ell), \notag \\
\tilde{h}_i^\ell
&= (1 + \gamma_i^\ell) \odot
   \mathrm{RMSNorm}(h_i^\ell) + \beta_i^\ell.
\label{eq:learned_projection}
\end{align}
Here, $g^\ell$ is a learned linear projection and $\odot$ denotes element-wise multiplication. The modulated features $\tilde{h}_i^\ell$ are then passed to the feed-forward block.

To train the policy to use this memory, we jointly optimize the memory attention modules (Eq.~\ref{eq:learned_projection}) and the action expert $\pi_\phi$, while keeping the pretrained VLM $\mathcal{F}_\theta$ frozen and introducing no additional large model. Given the target action chunk $x_t=a_{t:t+H}$ at timestep $t$, we use the flow-matching objective~\citep{lipman2024flow} as the imitation loss:
\begin{align*}
\mathcal{L}_{\text{flow}}
=
\mathbb{E}_{t,\tau,\epsilon}
[
\|v_{\phi}(x_t^\tau,\tau;\mathcal{F}_\theta(o_t,l),\mathcal{M}_t)
-(x_t-\epsilon)\|_2^2
],
\end{align*}
where $t$ is a uniformly sampled timestep, $\mathcal{M}_t$ holds the pairs of the chunks before $t$, and $x_t^\tau=(1-\tau)\epsilon+\tau x_t$ is the noisy action chunk with $\epsilon \sim \mathcal{N}(0,I)$ and $\tau \sim \mathrm{Beta}(1, 1.5)$~\citep{shukor2025smolvla}.

\subsection{Learning Strategy and Inference}\label{ssec:training}
\textbf{Training Strategy.} To make the memory VLA lightweight, we train SnapAct from a pretrained VLA and keep its VLM frozen. Following teacher forcing~\citep{williams1989learning}, the memory of each training sample is built from the ground-truth observations and actions of the demonstration before the current timestep. The training objective combines the imitation loss $\mathcal{L}_{\text{flow}}$ and the action reconstruction loss $\mathcal{L}_{\text{rec}}$:
\begin{align*}
\mathcal{L}(\phi, \psi) = \mathcal{L}_{\text{flow}}(\phi) + \mathcal{L}_{\text{rec}}(\psi),
\end{align*}
where the action expert reads each action summary token as $\mathrm{sg}[A_{jH}]$ in $\mathcal{L}_{\text{flow}}$, and $\mathrm{sg}[\cdot]$ denotes the stop-gradient operator~\citep{van2017neural}, so that this learning requires only a single stage, without separate two-stage training to pretrain the action encoder. Since past actions help predict future actions~\citep{torne2025learning} but the policy may take a shortcut by copying them~\citep{wen2020fighting}, we apply action dropout during training.
\\ \\
\noindent \textbf{Inference.} To further accelerate our visual-action memory, we implement a memory KV cache during each action generation, so that the keys and values of the tokens in $\mathcal{M}_t$ can be computed only once per policy call and reused across the denoising steps. After execution, $\mathcal{E}_\psi$ summarizes the chunk into $A_{iH}$, and we append $(O_{iH},A_{iH})$ to the memory. Inference only uses $\mathcal{F}_\theta$, $\pi_\phi$, and $\mathcal{E}_\psi$, and the decoder $\mathcal{D}_\psi$ is discarded after training.

%% file: sec/4_exp.tex
\section{Experiments}
\label{sec:exp}
\subsection{Experimental Setup}\label{ssec:setup}

\textbf{Evaluation Benchmarks and Baselines.}\label{ssec:benchmarks}\label{ssec:baselines} We evaluate SnapAct on two representative benchmarks for long-horizon memory-dependent manipulation.
We use LIBERO-Mem~\citep{chung2026rethinking} to analyze the object state tracking ability. LIBERO-Mem is built on LIBERO~\citep{liu2023libero} and its tasks can be grouped into four categories: picking and placing an object once (Single) or multiple times (Repeat), rearranging bowls using an empty plate (Rearrange), and tracking an object hidden in a basket (Occluded).
To further evaluate general embodied memory, we test our method on RoboMME~\citep{dai2026robomme}, which assesses temporal, spatial, object, and procedural memory through the Counting, Permanence, Reference and Imitation tasks, respectively.
Notably, the Imitation tasks will show a demonstration first, then test how the memory can retain its information to follow it from history.
Both benchmarks use the success rate as the metric.

For baselines, we train the base policy SmolVLA~\citep{shukor2025smolvla} without memory and three representative memory modules to compare their performance and efficiency. CAMP~\citep{wang2026camp}, HAMLET~\citep{koo2026hamlet}, and FrameSamp~\citep{dai2026robomme} keep the history as a recurrent state, tokens summarizing past observations, and frames sampled from the history, respectively.
All methods are fine-tuned from the same pretrained checkpoint with a frozen VLM and a trainable action expert for lightweight training.
The training data are the demonstrations of each benchmark, and the baselines follow their official implementations when available and are otherwise reproduced from their papers for fair comparison.

\noindent \textbf{Implementation Details.}\label{ssec:implementation} We use SmolVLA~\citep{shukor2025smolvla} with 450M parameters as the pretrained VLA and use its pretrained action chunk size $H = 50$ for all methods on both benchmarks.
For training, we follow the official SmolVLA setting to fine-tune all methods for 20K iterations with batch size 64 and learning rate $1\text{e}{-4}$ while keeping the VLM frozen.
All other training hyperparameters follow those of SmolVLA. For SnapAct, we set the memory window size $N$ to 13 on LIBERO-Mem and 49 on RoboMME, and adjust the memory window of each baseline to cover the full episode history.
LIBERO-Mem experiments are conducted on a single NVIDIA RTX 5090 GPU, and RoboMME experiments on a single NVIDIA H100 or H200 GPU.
Further details of the training, evaluation protocol and hyperparameters are provided in the supplementary material.

\subsection{Quantitative Evaluation}\label{ssec:quantitative}
\textbf{Object State Tracking.} We first evaluate object state tracking on LIBERO-Mem, where success requires maintaining the goal state until the end of the episode. This criterion requires the model to recognize task completion and stop any manipulation afterward.
As shown in Tab.~\ref{table:libero_mem}, SnapAct achieves the highest average success rate of 44.0\%.
It matches or outperforms CAMP on all tasks. Compared with HAMLET, SnapAct achieves a higher average success rate and performs better on all four Repeat tasks, suggesting action chunk summaries count more reliably than visual memory alone.
Compared with FrameSamp, SnapAct achieves higher success rates on both Single tasks and three of the four Repeat tasks, exceeding it by 5.5\% on average success rate. However, including the base policy, all methods achieve near-zero success rates on Rearrange tasks. 

\noindent \textbf{General Embodied Memory.} Beyond object state tracking, RoboMME tests more general memory ability for robot manipulation.
In Tab.~\ref{table:robomme}, SnapAct again reaches the highest average success rate of 18.8\%, compared to 5.5\% for the Base model and 13.0\% for the strongest baseline FrameSamp.
This 5.8\% lead over FrameSamp comes mainly from the Imitation task, where SnapAct averages 35.5\% against 16.0\%.
The largest gap appears on RouteStick (T16), where SnapAct reaches 64.0\% while no baseline exceeds 20.0\% (Fig.~\ref{fig:imitation}).
Since RoboMME provides the robot's joint states with each video demonstration, we derive demonstrated actions from these states as an additional modality.
SnapAct and CAMP use this action information via their visual-action memory designs, while FrameSamp and HAMLET retain only visual information.
However, CAMP reaches only 5.0\% on Imitation, indicating that the gain comes from how SnapAct maintains the action history in memory.

\subsection{Analysis of SnapAct}\label{ssec:analysis}
\textbf{Memory Efficiency.} Beyond the success rate, a lightweight memory should add little cost to the pretrained VLA.
Fig.~\ref{fig:efficiency} reports this cost on LIBERO-Mem along three axes: the average computation, the latency between each policy call, and the memory storage per episode, measured on a single RTX 5090 GPU.
The computation includes encoding the frames between policy calls and downsampling them to reduce memory storage as the episode grows, which dominates the cost to store visual information~\citep{dai2026robomme}. Compared to FrameSamp, SnapAct reaches a higher success rate with 12.8$\times$ less computation, 49$\times$ less storage, and nearly half the latency. While CAMP and HAMLET yield slightly lower storage or latency, they require separate memory pretraining and lack retrievable action history, lowering their success rates. Moreover, CAMP encodes every frame between consecutive policy calls, increasing its computation. By reusing the features encoded at each policy call, the visual anchors keep the computation of SnapAct close to that of the Base model (17.9 vs.\ 16.8 GFLOPs per step), adding only 1.1\,ms of latency per step.
\\ \\
\noindent \textbf{Effect of More Frames.} Since FrameSamp keeps all past frames, Fig.~\ref{fig:frames} varies the number of frames it samples from 4 to 64 to test whether more frames close its gap to SnapAct.
On LIBERO-Mem, more frames do not raise the success rate of FrameSamp beyond 38.5\%, while on RoboMME it ranges from 10.0\% to 13.0\%.
In contrast, SnapAct stays above FrameSamp at every frame count, with 44.0\% on LIBERO-Mem and 18.8\% on RoboMME.
This holds even when FrameSamp samples more frames than SnapAct keeps as anchors (up to 13 on LIBERO-Mem and 49 on RoboMME).
With the visual anchors alone and nearly the same cost, SnapAct without Action Token reaches 38.5\% and 9.1\%, respectively.
On RoboMME, this is below FrameSamp at every frame count.
Adding the action summary token then adds 5.5\% and 9.7\%.
These results show that the advantage of SnapAct over FrameSamp stems from the usage of the action summary tokens. However, adding more frames to the VLA under lightweight training (Sec.~\ref{ssec:implementation}) cannot further enhance the ability of the policy on memory-dependent tasks.
\input{figures/imitation}  
\\ \\
\noindent \textbf{Goal Achievement.} We analyze where the gain of SnapAct over FrameSamp comes from. Fig.~\ref{fig:goal} splits the success rate of Tab.~\ref{table:libero_mem} into Goal Reached and Goal Held.
Goal Reached is the ratio of episodes that reach the goal at some step, and Goal Held is the proportion of these holding the goal state at the end.
FrameSamp and SnapAct reach the goal about equally often (55.7\% vs.\ 55.0\%).
However, Goal Held is 10.8\% higher for SnapAct (80.0\% vs.\ 69.2\%).
These results show that SnapAct better recognizes task completion and stops further manipulation.
\\ \\
\noindent \textbf{Interpretability of Action Tokens.} Beyond these rates, we visualize how action tokens are represented in SnapAct memory during policy calls.
In Fig.~\ref{fig:rollout}(a), we demonstrate the trajectory of decoded action chunks from decoder $\mathcal{D}_\psi$. These actions follow the action history, indicating that our action token can sufficiently retain what the robot has done before. We further analyze the visual-action cross-attention for the action expert. Fig.~\ref{fig:rollout}(b) shows the attention map at $t=250$, when the robot moves the empty basket. At this step, we found that the action expert attends most to the action token, which represents the chunk that dropped the cream cheese into the nearest basket.
This shows that the action tokens not only preserve the executed actions but also let the policy retrieve a specific past moment (\eg, key action), making the memory informative. Additional visualizations are provided in the supplementary material.
\\ \\
\noindent \textbf{Enhancement of Action Memory.} In Fig.~\ref{fig:imitation}, we compare how action tokens improve imitation ability. On InsertPeg (Fig.~\ref{fig:imitation}(a)), the Base model and FrameSamp grasp the peg by the wrong end, whereas SnapAct grasps the same end as the demonstration. On RouteStick (Fig.~\ref{fig:imitation}(b)), both baselines take the wrong path around the sticks, whereas SnapAct follows the same path as the demonstration. These tasks require long-horizon interaction sequences that match the demonstration. By introducing action tokens, SnapAct captures information from both the demonstrated actions and the robot's own executed actions, helping the policy follow the desired motion trajectory.

\subsection{Ablation Study}\label{ssec:ablation}

In Tab.~\ref{table:ablation}, we ablate each memory component of SnapAct to evaluate the individual contributions of visual anchors and action tokens. Starting from the full SnapAct, 
removing the action tokens lowers the success rate on both benchmarks (38.5\% and 9.1\%), as the memory no longer records the interaction history between two visual anchors.
Without the visual anchors, performance also decreases (27.7\% and 12.3\%), as the memory fails to preserve fine-grained spatial details for accurate action localization.
Further removing visual anchors and action tokens causes performance drops (22.7\% and 5.5\%), indicating that the visual and action history contribute to memory-dependent manipulation. These results validate each component of SnapAct, which achieves strong performance while maintaining efficiency with a lightweight memory. We provide additional ablation studies in the supplementary material.
\input{tables/ablation}

%% file: figures/imitation.tex
\begin{figure*}[t]
  \centering
  \includegraphics[width=\textwidth]{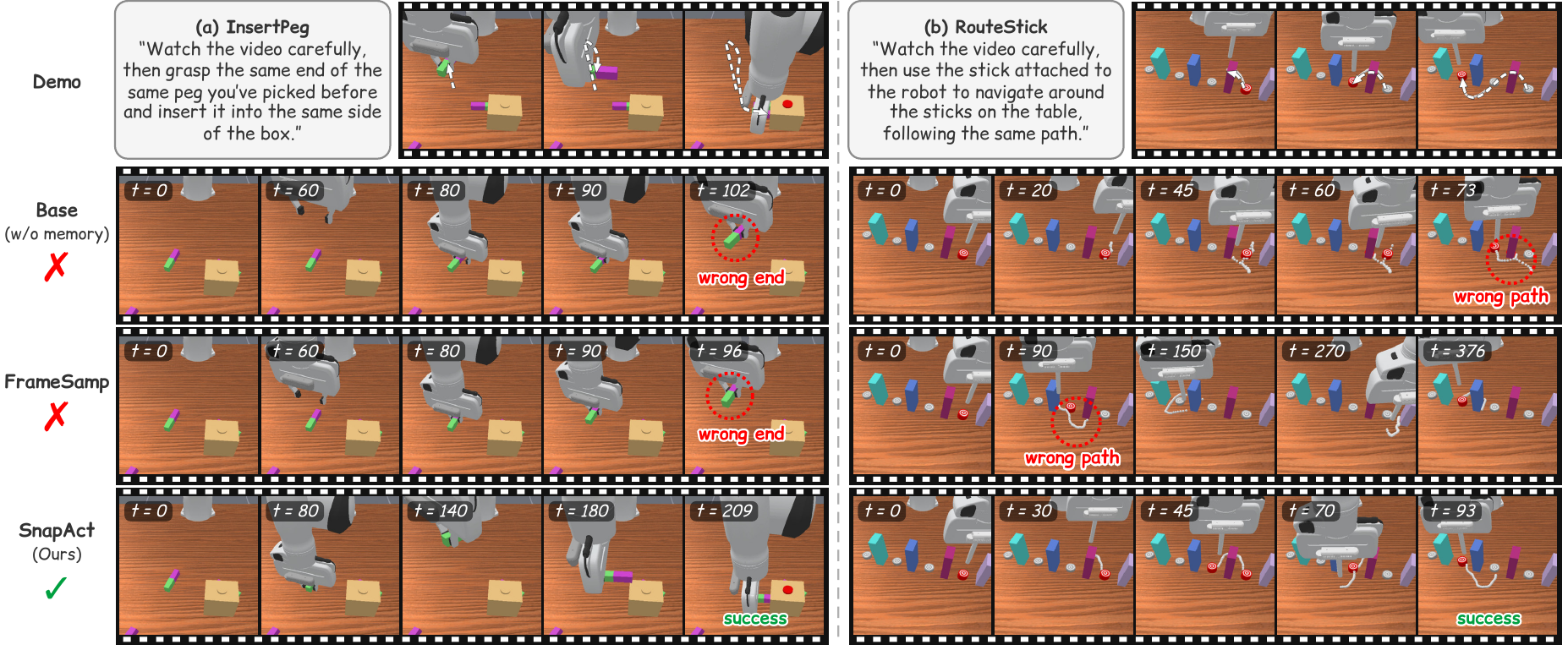}
  \caption{\textbf{Qualitative comparison on Imitation of RoboMME.} The demonstration is shown at the top, and the rollouts of the Base model, FrameSamp, and SnapAct are shown below. Red denotes failed rollouts, while green indicates the successful one.}
  \label{fig:imitation}
\end{figure*}

%% file: tables/ablation.tex
\begin{table}[t]
\centering
\caption{\textbf{Ablation study of SnapAct on LIBERO-Mem and RoboMME.} Ablation of our proposed visual anchors and action chunk summaries by removing one component at a time.}
\label{table:ablation}
\resizebox{\columnwidth}{!}{
\setlength{\aboverulesep}{0pt}\setlength{\belowrulesep}{0pt}\renewcommand{\arraystretch}{1.3}
\addtolength{\tabcolsep}{3.31499pt}%
\begin{tabular}{l cccc c}
\toprule
\textbf{LIBERO-Mem} & Single & Repeat & Rearrange & Occluded & Avg. \\
\midrule
Base & 25.8 & 7.5 & 0.0 & 72.5 & 22.7 \\
w/o Visual Anchor & 10.8 & 25.4 & 0.0 & 76.7 & 27.7 \\
w/o Action Token & 35.0 & 38.3 & \textbf{0.8} & 80.0 & 38.5 \\
\midrule
\rowcolor{ours} \textbf{SnapAct (Ours)} & \textbf{47.5} & \textbf{43.8} & \textbf{0.8} & \textbf{84.2} & \textbf{44.0} \\
\bottomrule
\noalign{\vskip 6pt}
\toprule
\textbf{RoboMME} & Counting & Permanence & Reference & Imitation & Avg. \\
\midrule
Base & 4.0 & 8.0 & 9.0 & 1.0 & 5.5 \\
w/o Visual Anchor & 4.5 & 4.0 & 19.0 & 21.5 & 12.3 \\
w/o Action Token & \textbf{9.5} & 6.5 & 12.0 & 8.5 & 9.1 \\
\midrule
\rowcolor{ours} \textbf{SnapAct (Ours)} & 7.0 & \textbf{10.5} & \textbf{22.0} & \textbf{35.5} & \textbf{18.8} \\
\bottomrule
\end{tabular}
}
\end{table}

%% file: sec/5_conclusion.tex
\vspace{-2pt}
\section{Conclusion}
\vspace{-2pt}
\label{sec:conclusion}
We introduce \emph{SnapAct}, an efficient visual-action memory framework for long-horizon, memory-dependent manipulation that remains lightweight yet informative through visual-action tokens. By reusing encoded observations as visual anchors and summarizing executed action chunks into a single token via self-reconstruction, SnapAct links interaction history with efficient representations for memory-enhanced policy learning. Extensive experiments on object state tracking and general embodied memory benchmarks show that SnapAct attains strong performance with computational overhead close to that of the base policy, while enabling action-native demonstration imitation and action token decoding that keeps every past moment retrievable.

%% file: sec/X_suppl.tex
\clearpage
\setcounter{page}{11}
\maketitlesupplementary

\section{Limitations}
\label{app:limitations}
{\longlastline
SnapAct is designed for memory-dependent tasks, and we do not expect its memory to help when the current observation alone is sufficient, since adding history can lower imitation performance~\citep{wen2020fighting,torne2025learning}.
In addition, our experiments are conducted in simulation, and the training memory is constructed from demonstrations via teacher forcing rather than from the policy's own rollouts.
However, these settings apply equally to all compared methods, which share the same pretrained checkpoint, frozen VLM, training data, and fine-tuning recipe.
In future work, we plan to explore rollout-based memory training and validate SnapAct on real-world robotic manipulation tasks.\par}

\section{Additional Experimental Setup}
\label{app:details}

\subsection{Algorithm}
\label{app:algorithm}
Algorithm~\ref{alg:algorithm} summarizes training and inference (Sec.~\ref{ssec:training}).
During training, SnapAct jointly optimizes the action expert and memory module in one stage with teacher-forced memory, sampling arbitrary timesteps $t$ with complete preceding $H$-step chunks ($j < \lfloor t/H \rfloor$).
At inference, it appends one visual-action pair to memory after each executed chunk.
\input{algorithm/algorithm}

\subsection{Implementation Details}
\label{app:implementation}
Our implementation follows the setup in Sec.~\ref{ssec:setup} of the main paper. We provide additional details here.
For each visual anchor, the 64 third-person camera tokens from the frozen VLM are average-pooled into 16 tokens of dimension 960.
Both $\mathcal{E}_\psi$ and $\mathcal{D}_\psi$ are two-layer Transformers with hidden dimension 256, producing 256-dimensional action summary tokens.
All 16 layers of the action expert attend to the memory via grouped-query cross-attention (4 query heads sharing 1 key-value head of dimension 256).
Each memory token carries a sinusoidal timestep embedding, while each visual anchor token additionally incorporates a 2D spatial grid embedding, and RoPE encodes temporal order.
During training, action dropout masks all action tokens with probability $p = 0.3$ on LIBERO-Mem and $p = 0.1$ on RoboMME; it is disabled in the w/o Visual Anchor ablation (Tab.~\ref{table:ablation}), where masking would empty the memory.
Following SmolVLA~\citep{shukor2025smolvla}, we use AdamW with a cosine scheduler (666 warmup steps over 20K iterations, decaying to $2.5\text{e}{-6}$).
Window sizes $N = 13$ and $N = 49$ cover 650 steps on LIBERO-Mem and 2,450 steps on RoboMME (encompassing both the video demonstration and up to 1,300 execution steps).
By default, we summarize each $H = 50$ chunk into $Q = 1$ action summary token, with chunk length and token count further ablated in Fig.~\ref{fig:supp_hq}.

To ensure fair comparison with previous works, we implement HAMLET~\citep{koo2026hamlet} and FrameSamp~\citep{dai2026robomme} on SmolVLA from their official codebases, and reproduce CAMP~\citep{wang2026camp} from its paper.
Specifically, the action expert attends to HAMLET and CAMP memory tokens as extra keys and values at every layer, while FrameSamp conditions the action expert via Modul, modulating each feed-forward input as in Eq.~\ref{eq:learned_projection}.
FrameSamp retains 16 tokens per frame, matching our visual anchors.
HAMLET summarizes each policy call into 4 learnable moment tokens.
CAMP uses a two-layer LSTM to maintain a recurrent memory, including the visual token, proprioceptive state, and executed action of every step. It builds a codebook of 128 codes for its recurrent state and includes a pretraining stage that reconstructs past actions from 32 DCT coefficients.
Following their protocols, HAMLET and CAMP first pretrain their moment tokens and recurrent memory, and then equip the action expert with them.
In addition, their first-stage pretraining steps (10K for HAMLET and 20K for CAMP) are excluded from the 20K fine-tuning budget, giving these baselines a slight advantage under their most favorable conditions.
Every baseline covers the full episode horizon: 8 and 16 sampled frames for FrameSamp, 14 and 50 policy calls (700 and 2,500 steps) for HAMLET, and 700- and 2,500-step windows for CAMP on LIBERO-Mem and RoboMME, respectively.

\subsection{Training Data Details}
\label{app:data}
\paragraph{LIBERO-Mem~\citep{chung2026rethinking}.}
LIBERO-Mem comprises 10 manipulation tasks, including Repeat tasks with 3--7 pick-and-place cycles.
Each task provides 120 demonstrations; we train on the first 100 by replaying recorded actions in the simulator and retaining the 902 successful replays (299,095 frames).
We evaluate all methods on the initial states of the remaining 20 demonstrations for each task.
To further analyze action memory interpretability in Tab.~\ref{table:supp_decode}, we keep 182 successful replays in our simulator reconstructed from the official test demonstrations across all 10 tasks.

\paragraph{RoboMME~\citep{dai2026robomme}.}
RoboMME contains 16 tasks across four categories, and nine of them begin with a video demonstration.
Each task provides 100 demonstrations; we train all methods on demonstrations 0--94, use 95--99 for validation, and evaluate on the official 50 test episodes per task. Specifically, we replay the training demonstrations in our environment and retain 1,445 valid demonstrations to construct the training set for each method across all 16 tasks.

\paragraph{Data Processing.}
For all methods, memory module training relies on preceding demonstration steps via teacher forcing (Sec.~\ref{ssec:training}). 
RoboMME provides each video demonstration as image frames paired with proprioceptive states~\citep{dai2026robomme}, from which we derive demonstrated actions using the next-step joint angles as joint targets and finger-width changes as gripper commands. 
Although all methods receive identical demonstrations, they utilize them according to their memory modalities: visual-only baselines (FrameSamp, HAMLET) retain only visual frames, whereas visual-action methods natively incorporate both visual observations and action histories. 
Specifically, SnapAct stores paired 50-step visual anchors and action tokens, while CAMP feeds both modalities into its LSTM during training and evaluation. 
On RoboMME, supervision loss is computed only on robot execution steps, while the preceding video demonstrations serve purely as memory context during training.

\subsection{Evaluation Setup}
\label{app:evaluation}
\input{tables/task_names}
\input{tables/supp_quant_tables}
\input{figures/supp_quant_figs}
\paragraph{LIBERO-Mem Evaluation.}
Tab.~\ref{table:libero_tasks} lists the tasks, instructions, and step budgets for LIBERO-Mem.
Following the official protocol, we report each result over three random seeds and require an episode to maintain the goal state until the end of its step budget (\eg, the policy must stop rather than picking up the bowl again).

\paragraph{RoboMME Evaluation.}
Tab.~\ref{table:robomme_tasks} specifies tasks T1--T16 for RoboMME and marks the nine video-demonstration tasks.
We evaluate the final checkpoint on 50 official test episodes for each task.
For video-demonstration tasks, the memory first ingests the pre-execution demonstration according to each method's modality, and the policy is then evaluated under this context.
All methods follow the same lightweight frozen-VLM setup described in Sec.~\ref{ssec:implementation}.

\paragraph{Evaluation Metrics.}
On LIBERO-Mem, \textit{Success Rate} is the official metric~\citep{chung2026rethinking}: the goal state must hold until the episode ends, and any further movement that breaks the completed goal (\eg, an extra Repeat cycle) counts as an overshoot failure.
To analyze failure modes, we decompose \textit{Success Rate} into two components: \textit{Goal Reached} counts episodes reaching the goal at any step, and \textit{Goal Held} is the proportion of \textit{Goal Reached} episodes that still succeed, so $\textit{Success Rate} = \textit{Goal Reached} \times \textit{Goal Held}$.
To quantify evaluation uncertainty across both benchmarks, we also report 95\% confidence intervals via 10,000 bootstrap resamples over test episodes for each baseline.

\paragraph{Efficiency Measurement.}
On LIBERO-Mem, we measure per-step computation and latency by summing VLA policy execution and intermediate frame encoding, divided by the chunk size ($H = 50$), while throughput measures executed actions per second across 16 concurrent episodes; all timings are measured on a single RTX 5090.
For memory storage, we report the size of memory tokens for the longest episode (reaching the full window).
FrameSamp stores every past frame, HAMLET stores its moment tokens, CAMP retains its recurrent state, and SnapAct stores one visual anchor and one action chunk per policy call.

\vspace{-3pt}
\section{Additional Experimental Results}
\label{app:results}

\vspace{1.5pt}
\subsection{Additional Quantitative Results}
\label{app:quantitative}
\input{figures/supp_rollout}
\vspace{1.5pt}
\paragraph{Performance Confidence Intervals.}
Fig.~\ref{fig:supp_ci} shows the performance improvements of SnapAct over all memory baselines on LIBERO-Mem and RoboMME, along with their 95\% confidence intervals. Under the same backbone and training recipe, SnapAct outperforms all baselines with all confidence intervals lying entirely above zero, suggesting that SnapAct is likely to achieve better performance. In particular, compared to FrameSamp, SnapAct improves the success rate from 38.5\% to 44.0\% on LIBERO-Mem and from 13.0\% to 18.8\% on RoboMME.

\paragraph{Memory Efficiency Comparison.}
Tab.~\ref{table:supp_cost} provides a detailed efficiency comparison across all baselines. Compared with FrameSamp, SnapAct achieves higher success rates with $12.8\times$ less computation, $49\times$ less storage, half the latency, and $6.8\times$ higher throughput. While HAMLET incurs slightly lower computational cost, it uses only visual observations, which results in lower success rates. CAMP encodes every intermediate frame, requiring $12.7\times$ more computation but achieving lower success rates. Including action tokens only slightly increases the memory overhead of SnapAct, while its performance improves consistently.

\input{figures/supp_attention}
\paragraph{Action Decoding Accuracy.}
Tab.~\ref{table:supp_decode} evaluates chunk reconstruction on test demonstrations and each policy's test rollouts. We report gripper accuracy (Acc.), coefficient of determination ($R^2$), and median maximum (Max) and final-step (End) deviations.
SnapAct decodes each action token via $\mathcal{D}_\psi$ and maps the decoded actions to end-effector motion using least squares. CAMP recursively aggregates past observations and actions into a single recurrent state, whose prediction head directly estimates past end-effector positions. On demonstrations, SnapAct achieves 99.6\% gripper accuracy ($R^2 = 0.99$), with 5.0\,mm Max and 3.8\,mm End deviations, compared to CAMP (81.8\%, 118.9\,mm). On rollouts, it maintains 98.7\% accuracy and 7.1\,mm Max deviation, compared to 74.9\% and 110.2\,mm for CAMP. These results show that the action tokens decoded for each action chunk in SnapAct preserve fine-grained motion information more effectively than a single recurrent state in CAMP.

\vspace{-5pt}
\paragraph{Action Token Intervention.}
In Fig.~\ref{fig:supp_demo_iv}, we perform test-time interventions on RoboMME Imitation tasks while keeping all demonstration visual anchors unchanged. We perform interventions by shuffling the demonstrated action tokens (\textit{Shuffle}) or masking a random half (\textit{Mask 50\%}) or all of them (\textit{Mask 100\%}), with success rates averaged over three random seeds.
\textit{Mask 100\%} sharply reduces Imitation success from 35.5\% to 5.8\%, while \textit{Mask 50\%} and \textit{Shuffle} reduce it to 9.7\% and 15.7\%, respectively. These results show that SnapAct relies on both the content and temporal order of its action tokens, as disrupting either severely degrades long-horizon imitation performance.

\vspace{5pt}
\subsection{Additional Qualitative Results}
\label{app:qualitative}
\paragraph{Decoded Action Tokens.}
In Fig.~\ref{fig:supp_rollout}, we present decoded action tokens from successful SnapAct rollouts on four RoboMME tasks without video demonstrations: PickHighlight, ButtonUnmask, ButtonUnmaskSwap, and PickXtimes. The action chunks reconstructed by $\mathcal{D}_\psi$ closely track the executed trajectories across diverse movements, from pressing buttons to picking and placing cubes, demonstrating that SnapAct's action tokens reliably preserve motion history beyond LIBERO-Mem.

\vspace{-4pt}
\paragraph{Memory Attention Visualization.}
To analyze our action-native imitation, we further illustrate SnapAct's memory attention map on the RouteStick task in Fig.~\ref{fig:supp_attention}.
The action expert attends most strongly to the relevant demonstration action token (at $t=100$), guiding action prediction along the demonstrated trajectory that the policy needs to follow.
Consistent with the test-time interventions in Fig.~\ref{fig:supp_demo_iv}, this confirms that SnapAct retrieves and leverages demonstrated action tokens during long-horizon execution.

\vspace{-4pt}
\paragraph{Imitation Rollout Comparisons.}
In Fig.~\ref{fig:supp_imitation}, we present additional qualitative comparisons on InsertPeg and RouteStick.
On InsertPeg (Fig.~\ref{fig:supp_imitation}(a)), the Base model grasps the wrong peg and FrameSamp fails to complete the insertion; on RouteStick (Fig.~\ref{fig:supp_imitation}(b)), both baselines deviate from the demonstrated path.
In contrast, SnapAct accurately follows the demonstrated trajectory and successfully completes both tasks, highlighting the effectiveness of its action-native memory in preserving demonstrated actions.

\vspace{8pt}
\subsection{Additional Ablation Study}
\label{app:ablation}
\input{figures/supp_imitation}
\def\imitationpage{16}%
\ifnum\imitationpage>0\relax
  \expandafter\onpage\expandafter{\imitationpage}{2}{\input{figures/supp_ablation_stack}}%
\fi
\paragraph{Ablation Study on Action Representations.}
For an efficient action representation, the memory should preserve performance while reducing token count and maintaining interpretability. In Tab.~\ref{table:supp_actrep}, we explore three alternative design choices: \textit{Raw Actions} (all $H = 50$ actions as separate tokens), \textit{MLP} (flattening each chunk and projecting it to one token), and \textit{w/o $\mathcal{L}_{\text{rec}}$} ($\mathcal{E}_\psi$ trained with $\mathcal{L}_{\text{flow}}$ alone, without reconstruction or stop-gradient).
While \textit{Raw Actions} reaches 20.0\% on RoboMME, it uses $50\times$ more action tokens and drops to 38.7\% on LIBERO-Mem.
\textit{MLP} degrades on both benchmarks and loses interpretability, while \textit{w/o $\mathcal{L}_{\text{rec}}$} reaches 44.5\% on LIBERO-Mem but drops to 15.3\% on RoboMME without decodability.
In contrast, SnapAct performs strongly on both with one interpretable token per chunk, so we adopt our encoder with $\mathcal{L}_{\text{rec}}$ as default.

\paragraph{Ablation Study on Chunk Length.}
In Fig.~\ref{fig:supp_hq} (left), we study the effect of chunk length $H$ on RoboMME while keeping all other settings fixed.
We observe that $H = 25$ performs comparably to $H = 50$ (17.0\% vs.\ 18.8\%), whereas $H = 75$ degrades performance to 14.4\%, mainly on Imitation (23.5\% vs.\ 35.5\%).
Therefore, we adopt $H = 50$ as our default, matching SmolVLA's pretrained chunk size without altering its control horizon.

\paragraph{Ablation Study on Action Token Count.}
In Fig.~\ref{fig:supp_hq} (right), we vary the number of action summary tokens per chunk, using $Q$ learnable queries in $\mathcal{E}_\psi$ and jointly decoding them with $\mathcal{D}_\psi$.
While $Q = 2$ yields a slight gain (19.1\% vs.\ 18.8\%), $Q = 4$ drops to 18.4\%, showing limited benefit from additional action summary tokens.
For simplicity, we adopt $Q = 1$ as our default implementation.

\section{Additional Related Works}
\label{app:related_works}
\paragraph{Memory-Augmented VLAs.}
{\longlastline
Orthogonal to the episodic memories reviewed in Sec.~\ref{sec:related_works}, retrieval-based methods such as MAP-VLA~\citep{li2025mapvla} and RICL~\citep{sridhar2025ricl} retrieve prompts or demonstrations from an external library rather than maintaining the current episode's interaction history.
Recently, 2AM~\citep{hu20262am} offloads task memory to an external multimodal agent that steers a stateless policy with language and 2D spatial hints, while Divide-and-Remember~\citep{yu2026divide} recursively selects action-relevant tokens from visual history via a selector trained with imitation loss.
However, these methods rely on an external library or agent, or retain visual observations alone without recording executed robot actions.\par}

\paragraph{Action History in Robot Policies.}
{\longlastline
Beyond visual observations, several robot policies use action history for temporal consistency.
Past-Token Prediction~\citep{torne2025learning} predicts past and future actions while conditioning on dense past frames, and TemporalFlow-VLA~\citep{yang2026temporalflow} supervises its history queries with state-derived motion only during training, conditioning them on visual history alone at inference.
UniVLA~\citep{bu2025univla}, LTM~\citep{sun2026ltm}, and EvoMem-VLA~\citep{na2026evomem} rely on observation-inferred latent actions, transitions, or visual deltas rather than executed robot actions.
Separately, action-chunk tokenizers such as VQ-BeT~\citep{lee2024behavior}, QueST~\citep{mete2024quest}, and FAST~\citep{pertsch2025fast} discretize future action chunks for autoregressive generation rather than encoding executed history (see Sec.~\ref{ssec:rw_action} for executed-action memories).
In contrast, SnapAct maintains a lightweight episodic memory with a frozen VLM and no external agent, pairing each visual anchor with a self-supervised token that summarizes the executed actions between policy calls.\par}

\makeatletter
\ifnum\imitationpage>0\relax
  \ifnum\value{page}=\imitationpage\relax
    \if@firstcolumn
      \vfill\newpage\nolinenumbers\null\linenumbers
    \fi
  \fi
\fi
\makeatother

%% file: algorithm/algorithm.tex
\begin{algorithm}[t]
\caption{Training and inference of SnapAct (Sec.~\ref{ssec:training})}
\label{alg:algorithm}
\small
\renewcommand{\algorithmicrequire}{\textbf{Input:}}
\renewcommand{\algorithmicensure}{\textbf{Output:}}
\renewcommand{\algorithmicendfor}{\algorithmicend}
\algsetup{linenosize=\scriptsize\bfseries, linenodelimiter={}}
\newcommand{\algcomment}[1]{\item[] {\ttfamily\footnotesize // #1}}
\begin{algorithmic}[1]
\REQUIRE Demonstrations, pretrained VLA with frozen VLM $\mathcal{F}_\theta$ and action expert $\pi_\phi$, chunk length $H$, window $N$, action dropout rate $p$, denoising steps $T$
\ENSURE Trained $\pi_\phi$ and action encoder $\mathcal{E}_\psi$
\algcomment{Training}
\STATE Initialize $\mathcal{E}_\psi$, $\mathcal{D}_\psi$, and the memory attention of $\pi_\phi$ randomly
\FOR{each training iteration}
\STATE Sample $(o_t, l, x_t = a_{t:t+H})$ from the demonstrations;\newline $i \leftarrow \lfloor t/H \rfloor$
\algcomment{One sample per batch for simplicity}
\algcomment{Teacher-forced memory}
\STATE $O_{jH} \leftarrow \mathrm{Enc}_\theta(o_{jH})$, $A_{jH} \leftarrow \mathcal{E}_\psi(a_{jH:(j+1)H})$ for $j < i$
\STATE Build $\mathcal{M}_t$ from $(O_{jH}, \mathrm{sg}[A_{jH}])$ and $\mathrm{Enc}_\theta(o_t)$ (Eq.~\ref{eq:memory})
\algcomment{Action dropout}
\STATE With probability $p$, hide all $\mathrm{sg}[A_{jH}]$ in $\mathcal{M}_t$
\algcomment{Single-stage objective}
\STATE Sample $\epsilon \sim \mathcal{N}(0, I)$ and $\tau$ as in SmolVLA
\STATE $x_t^\tau \leftarrow (1-\tau)\epsilon + \tau x_t$
\STATE $\mathcal{L}_{\text{flow}} \leftarrow \|v_\phi(x_t^\tau, \tau; \mathcal{F}_\theta(o_t, l), \mathcal{M}_t) - (x_t - \epsilon)\|_2^2$
\STATE $\mathcal{L}_{\text{rec}} \leftarrow$ Eq.~\ref{eq:rec} averaged over the chunks $j < i$
\STATE Update $\phi$ and $\psi$ with $\mathcal{L} = \mathcal{L}_{\text{flow}} + \mathcal{L}_{\text{rec}}$
\ENDFOR
\algcomment{Inference}
\STATE $\mathcal{M} \leftarrow$ the pairs of the video demonstration, if any
\FOR{each policy call $i = 0, 1, \dots$}
\STATE $O_{iH} \leftarrow$ visual tokens $\mathrm{Enc}_\theta(o_{iH})$ of $\mathcal{F}_\theta(o_{iH}, l)$
\STATE $\mathcal{M}_{iH} \leftarrow$ the latest $N$ pairs of $\mathcal{M}$ and $O_{iH}$ (Eq.~\ref{eq:memory})
\algcomment{Memory KV-Cache}
\STATE Compute the keys and values of $\mathcal{M}_{iH}$ once per call
\STATE $x^0 \sim \mathcal{N}(0, I)$
\FOR{$\tau = 0, \frac{1}{T}, \dots, \frac{T-1}{T}$}
\STATE $x^{\tau + 1/T} \leftarrow x^\tau + \frac{1}{T} v_\phi(x^\tau, \tau; \mathcal{F}_\theta(o_{iH}, l), \mathcal{M}_{iH})$
\ENDFOR
\STATE Execute $a_{iH:(i+1)H} \leftarrow x^1$
\STATE $A_{iH} \leftarrow \mathcal{E}_\psi(a_{iH:(i+1)H})$; append $(O_{iH}, A_{iH})$ to $\mathcal{M}$
\ENDFOR
\end{algorithmic}
\end{algorithm}

%% file: tables/task_names.tex
\begin{table}[t]
\centering
\caption{\textbf{Tasks of LIBERO-Mem.} Categories, short names, official instructions, and step budgets for LIBERO-Mem.}
\label{table:libero_tasks}
\footnotesize
\setlength{\tabcolsep}{4pt}\setlength{\aboverulesep}{0pt}\setlength{\belowrulesep}{0pt}\renewcommand{\arraystretch}{1.10}
\begin{tabularx}{\linewidth}{l l >{\raggedright\arraybackslash}X c}
\toprule
Group & Task & Instruction & Budget \\
\midrule
\rowcolor{grpA} Single & Bowl & pick up the bowl and place it back on the plate & 200 \\
\rowcolor{grpA} & Bottle & lift the bottle and put it down on the plate & 290 \\
\midrule
\rowcolor{grpB} Repeat & Bowl $\times$3 & lift the bowl and place it back on the plate 3 times & 320 \\
\rowcolor{grpB} & Bottle $\times$3 & pick up the bottle and put it down the plate 3 times & 370 \\
\rowcolor{grpB} & Bowl $\times$5 & lift the bowl and place it back on the plate 5 times & 450 \\
\rowcolor{grpB} & Bowl $\times$7 & pick up the bowl and place it on the plate 7 times & 655 \\
\midrule
\rowcolor{grpC} Rearrange & Swap & swap the 2 bowls on their plates using the empty plate & 480 \\
\rowcolor{grpC} & Rotate & rotate the 3 bowls on their plates from left to right using the empty plate & 675 \\
\midrule
\rowcolor{grpD} Occluded & Filled basket & put the cream cheese in the nearest basket and place that basket in the center & 390 \\
\rowcolor{grpD} & Empty basket & put the cream cheese in the nearest basket and place the empty basket in the center & 390 \\
\bottomrule
\end{tabularx}
\end{table}

\begin{table}[t]
\centering
\caption{\textbf{Tasks of RoboMME.} Task indices (T1--T16), categories, names, and video demonstration indicators for RoboMME.}
\label{table:robomme_tasks}
\footnotesize
\setlength{\tabcolsep}{4pt}\setlength{\aboverulesep}{0pt}\setlength{\belowrulesep}{0pt}\renewcommand{\arraystretch}{1.10}
\begin{tabularx}{\linewidth}{l l >{\raggedright\arraybackslash}X c}
\toprule
Index & Category & Task & Video Demo. \\
\midrule
\rowcolor{grpA} T1 & Counting & BinFill & \\
\rowcolor{grpA} T2 & & PickXtimes & \\
\rowcolor{grpA} T3 & & SwingXtimes & \\
\rowcolor{grpA} T4 & & StopCube & \\
\midrule
\rowcolor{grpB} T5 & Permanence & ButtonUnmask & \\
\rowcolor{grpB} T6 & & VideoUnmask & \checkmark \\
\rowcolor{grpB} T7 & & VideoUnmaskSwap & \checkmark \\
\rowcolor{grpB} T8 & & ButtonUnmaskSwap & \\
\midrule
\rowcolor{grpC} T9 & Reference & PickHighlight & \\
\rowcolor{grpC} T10 & & VideoRepick & \checkmark \\
\rowcolor{grpC} T11 & & VideoPlaceButton & \checkmark \\
\rowcolor{grpC} T12 & & VideoPlaceOrder & \checkmark \\
\midrule
\rowcolor{grpD} T13 & Imitation & MoveCube & \checkmark \\
\rowcolor{grpD} T14 & & InsertPeg & \checkmark \\
\rowcolor{grpD} T15 & & PatternLock & \checkmark \\
\rowcolor{grpD} T16 & & RouteStick & \checkmark \\
\bottomrule
\end{tabularx}
\vspace{-4pt}
\end{table}

%% file: tables/supp_quant_tables.tex
\begin{table*}[t]
\centering
\begin{minipage}[t]{0.485\textwidth}
\input{tables/supp_cost}
\end{minipage}\hfill
\begin{minipage}[t]{0.485\textwidth}
\input{tables/supp_decode}
\end{minipage}
\end{table*}

%% file: tables/supp_cost.tex
\centering
\caption{\textbf{Efficiency comparison of memory modules on LIBERO-Mem.} SnapAct achieves the highest success rate (44.0\%) at 12.8$\times$ lower compute and 49$\times$ less storage than FrameSamp. HAMLET is cheaper but stores only VLM summaries (8.8\% lower), while CAMP encodes every frame (12.7$\times$ compute).}
\label{table:supp_cost}
\resizebox{\linewidth}{!}{
\setlength{\aboverulesep}{0pt}\setlength{\belowrulesep}{0pt}\renewcommand{\arraystretch}{1.3}
\begin{tabular}{@{} l cccc >{\columncolor{ours}}c}
\toprule
\multirow{2}{*}{Method} & Compute & Storage & Latency & Throughput & SR \\
& (GFLOPs/step) $\downarrow$ & (KB) $\downarrow$ & (ms/step) $\downarrow$ & (actions/s) $\uparrow$ & (\%) $\uparrow$ \\
\midrule
SmolVLA~\citep{shukor2025smolvla} & 16.8 & 0 & 1.67 & 4,723 & 22.7 \\
\quad + CAMP~\citep{wang2026camp} & 227.8 & 1 & 4.61 & 530 & 29.8 \\
\quad + HAMLET~\citep{koo2026hamlet} & 16.9 & 100 & 1.74 & 4,545 & 35.2 \\
\quad + FrameSamp~\citep{dai2026robomme} & 228.7 & 20,000 & 5.46 & 531 & 38.5 \\
\cmidrule(l){1-6}
\quad + \textbf{SnapAct (Ours)} & 17.9 & 410 & 2.76 & 3,604 & \textbf{44.0} \\
\bottomrule
\end{tabular}
}

%% file: tables/supp_decode.tex
\centering
\caption{\textbf{Decoding accuracy of action memory on LIBERO-Mem.} We measure chunk recovery on test demonstrations and each policy's own rollouts. CAMP folds history into one recurrent state and exhibits large deviations, whereas SnapAct's per-chunk tokens preserve fine-grained motion in both settings.}
\label{table:supp_decode}
{\scriptsize  %
\setlength{\aboverulesep}{0pt}\setlength{\belowrulesep}{0pt}\renewcommand{\arraystretch}{1.45}\setlength{\tabcolsep}{3.6pt}
\ifdefined\suppdecodedevw\else\newlength{\suppdecodedevw}\fi
\settowidth{\suppdecodedevw}{Median Deviation (mm)}
\setlength{\suppdecodedevw}{\dimexpr(\suppdecodedevw-2\tabcolsep)/2\relax}
\begin{tabular}{cc cc w{c}{\suppdecodedevw} w{c}{\suppdecodedevw}}
\toprule
\multirow{2}{*}{Trajectory} & \multirow{2}{*}{Method} & \multicolumn{2}{c}{Gripper Command} & \multicolumn{2}{c}{Median Deviation (mm)} \\
\noalign{\vskip-0.05em}\cmidrule[0.05em](lr){3-4}\cmidrule[0.05em](lr){5-6}
& & Acc. (\%) $\uparrow$ & $R^2$ $\uparrow$ & Max $\downarrow$ & End $\downarrow$ \\
\midrule
& CAMP & 81.8 & 0.44 & 118.9 & 99.5 \\
\multirow{-2}{*}{Demonstration} & \cellcolor{ours}\textbf{SnapAct (Ours)} & \cellcolor{ours}\textbf{99.6} & \cellcolor{ours}\textbf{0.99} & \cellcolor{ours}\textbf{5.0} & \cellcolor{ours}\textbf{3.8} \\
\midrule
& CAMP & 74.9 & 0.27 & 110.2 & 90.6 \\
\multirow{-2}{*}{Rollout} & \cellcolor{ours}\textbf{SnapAct (Ours)} & \cellcolor{ours}\textbf{98.7} & \cellcolor{ours}\textbf{0.95} & \cellcolor{ours}\textbf{7.1} & \cellcolor{ours}\textbf{5.5} \\
\bottomrule
\end{tabular}
}

%% file: figures/supp_quant_figs.tex
\begin{figure*}[t]
\centering
\begin{minipage}[t]{0.485\textwidth}
\input{figures/supp_ci}
\end{minipage}\hfill
\begin{minipage}[t]{0.485\textwidth}
\input{figures/supp_demo_iv}
\end{minipage}\par
\vspace{6pt}
\end{figure*}

%% file: figures/supp_ci.tex
  \centering
  \includegraphics[width=\linewidth]{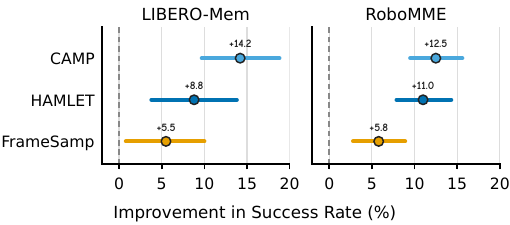}
  \caption{\textbf{Improvement over memory baselines.} Success rate improvement of SnapAct over each memory baseline on the same test episodes (dots) with 95\% confidence intervals (bars); the dashed line marks zero improvement. All intervals remain strictly above zero on both LIBERO-Mem and RoboMME.}
  \label{fig:supp_ci}

%% file: figures/supp_demo_iv.tex
  \centering
  \includegraphics[width=\linewidth]{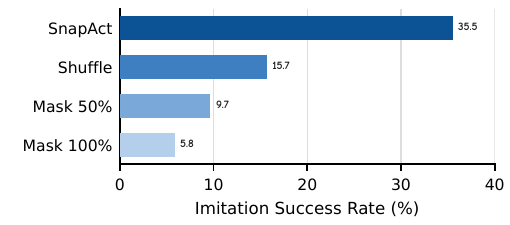}
  \caption{\textbf{Action token intervention on RoboMME.} Demonstrated action tokens are shuffled (\textit{Shuffle}) or masked (\textit{Mask 50\%}, \textit{Mask 100\%}) at test time with visual anchors intact. Perturbing them sharply drops Imitation success, confirming that SnapAct relies on both their content and temporal order in its visual-action memory.}
  \label{fig:supp_demo_iv}

%% file: figures/supp_rollout.tex
\begin{figure*}[t]
  \centering
  \includegraphics[width=0.83\textwidth]{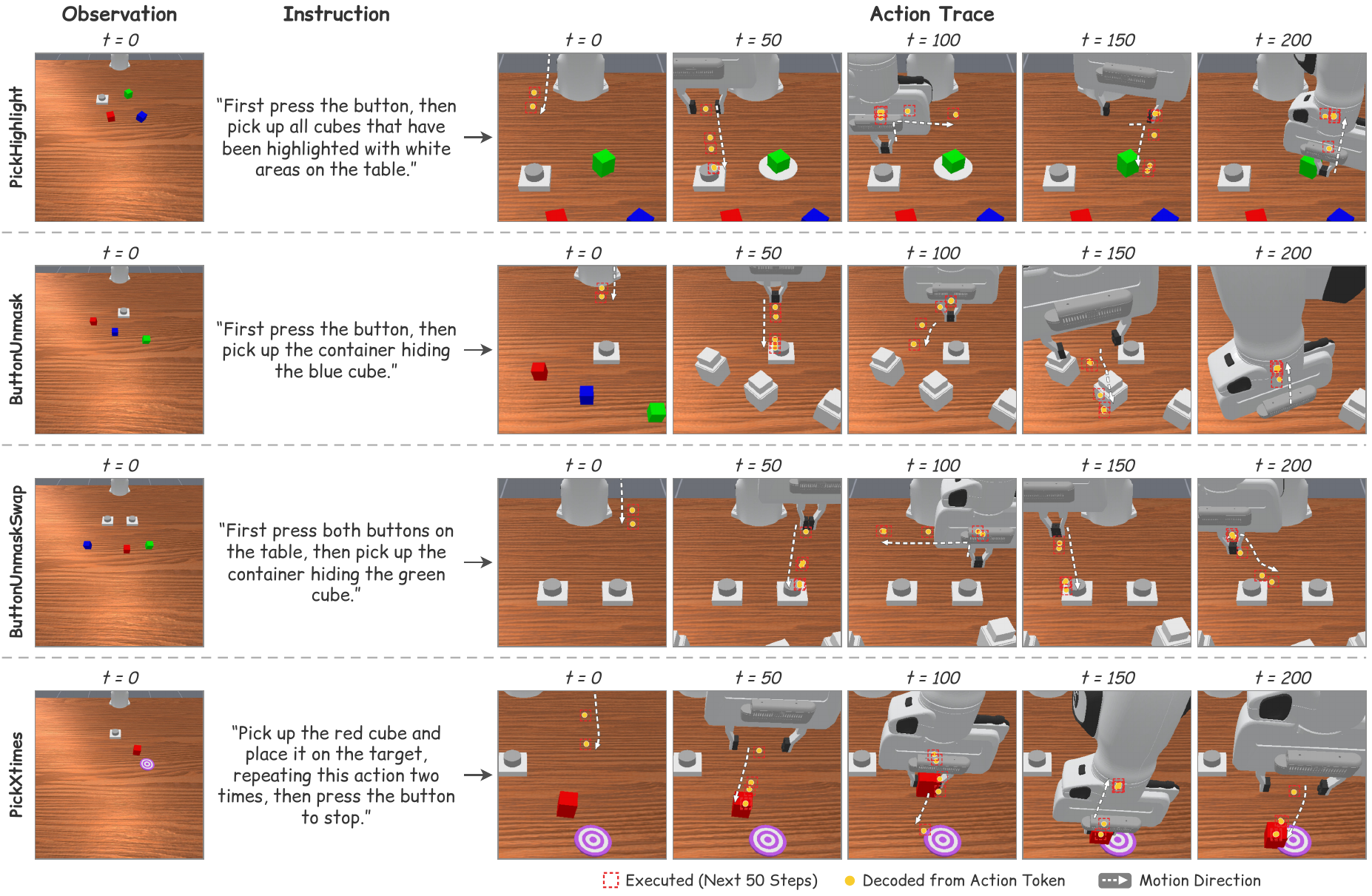}
  \caption{\textbf{Decoded action trajectories on RoboMME.} As in Fig.~\ref{fig:rollout}(a), we decode each action token back into an action chunk with $\mathcal{D}_\psi$ and replay it from the state where the chunk started. Red dashed boxes denote executed steps and yellow dots denote decoded steps (with arrows showing motion direction), which closely align across diverse manipulation skills without video demonstrations.}
  \label{fig:supp_rollout}
  \vspace{8pt}
\end{figure*}

%% file: figures/supp_attention.tex
\begin{figure*}[t]
  \centering
  \includegraphics[width=0.87\textwidth]{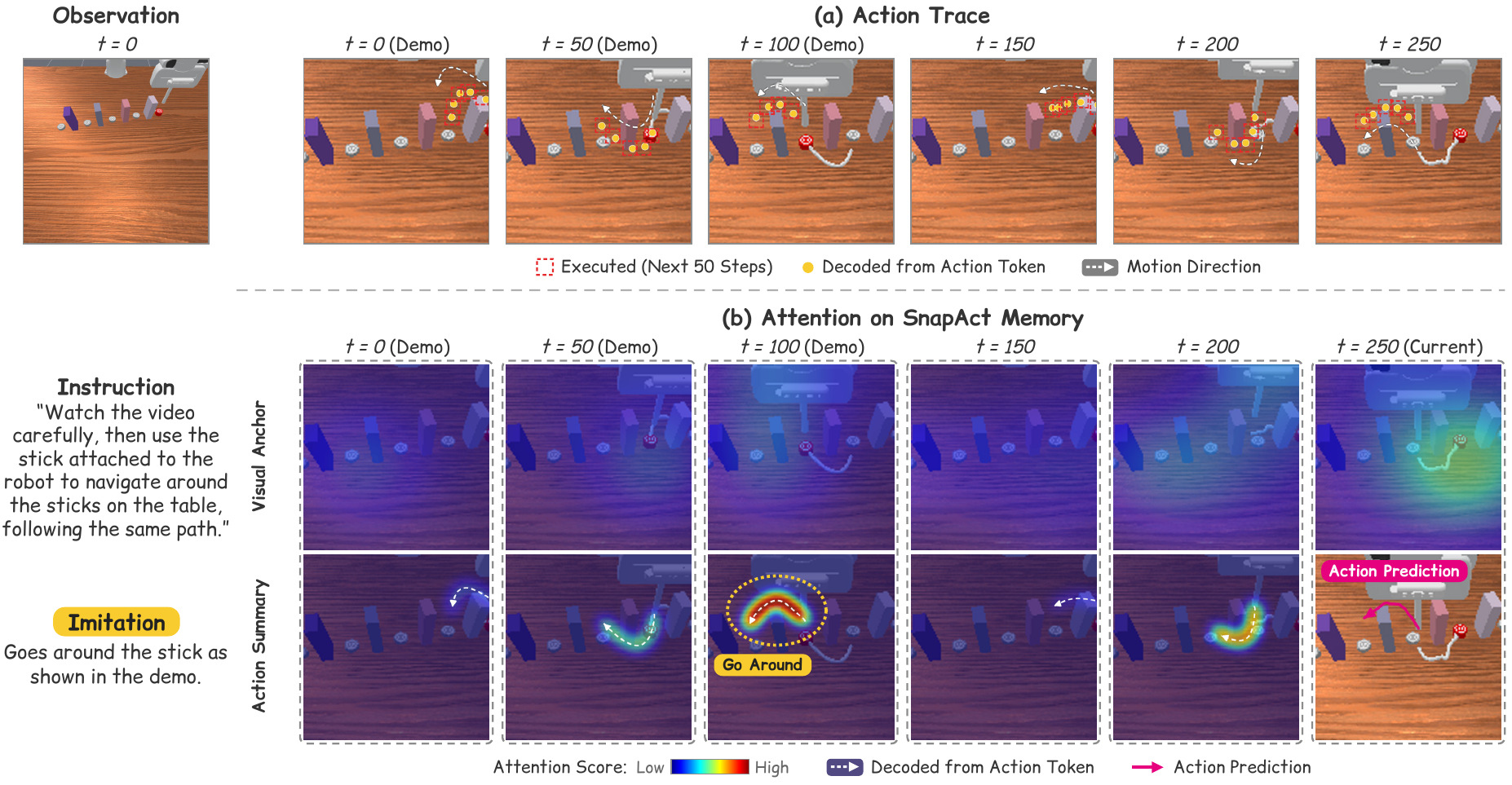}
  \caption{\textbf{Action decoding and memory attention on the RouteStick imitation task.} (a) We decode each action token with $\mathcal{D}_\psi$ and compare it with the executed or demonstrated (Demo) actions. (b) At $t=250$, the action expert attends most to the action token at $t=100$ representing the demonstrated motion around a stick, and the predicted chunk follows the same arc.}
  \label{fig:supp_attention}
\end{figure*}

%% file: figures/supp_imitation.tex
\begin{figure*}[t]
  \centering
  \includegraphics[width=0.83\textwidth]{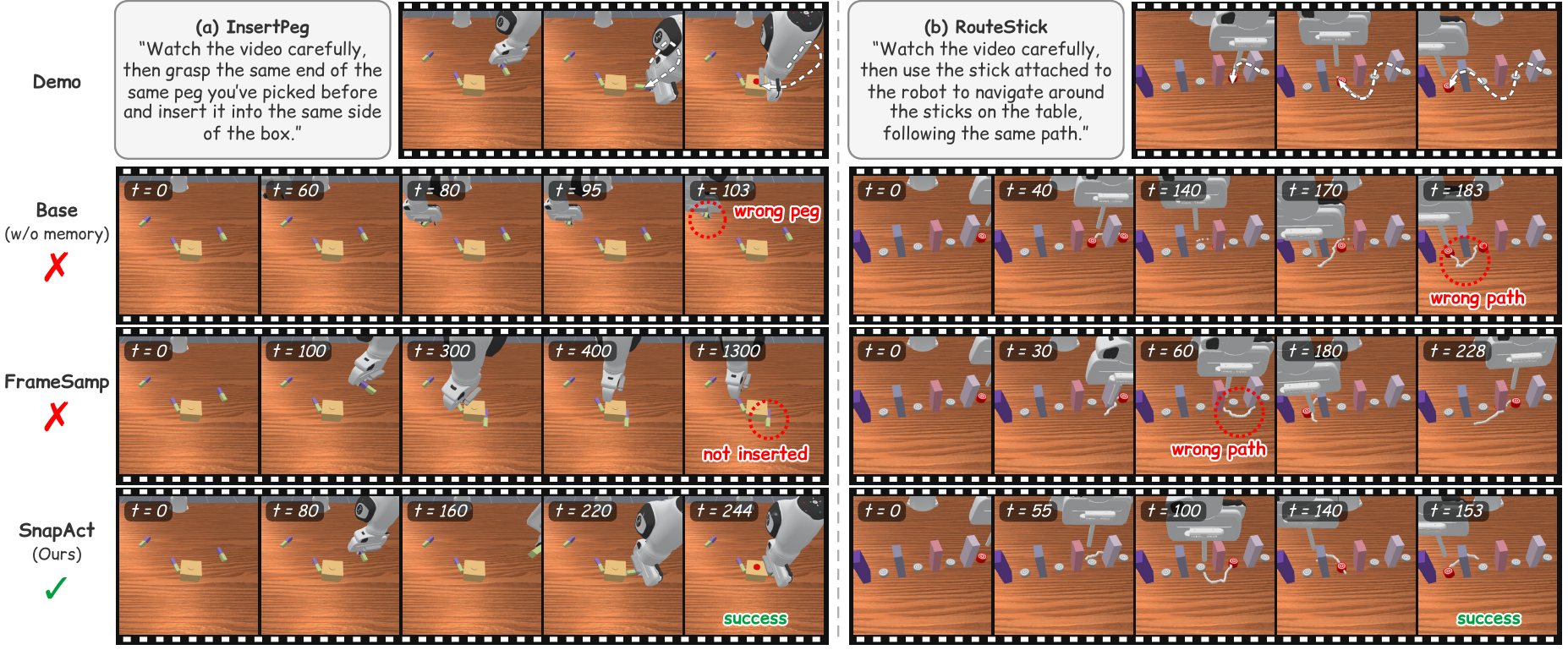}
  \caption{\textbf{Qualitative rollout comparisons on RoboMME Imitation.} As in Fig.~\ref{fig:imitation}, the demonstration is shown at the top, and the rollouts of the Base model, FrameSamp, and SnapAct are shown below, with $t$ measured from the end of the video demonstration. Red denotes failed rollouts, while green indicates the successful ones on InsertPeg (a) and RouteStick (b).}
  \label{fig:supp_imitation}
\end{figure*}

%% file: figures/supp_ablation_stack.tex
\begin{table}[t!]
\centering
\begin{minipage}{\linewidth}
\centering
\captionsetup{type=table}%
\input{tables/supp_actrep}
\end{minipage}

\vspace{20pt}%
\begin{minipage}{\linewidth}
\centering
\captionsetup{type=figure}
\input{figures/supp_hq}
\end{minipage}
\end{table}

%% file: tables/supp_actrep.tex
\centering
\caption{\textbf{Ablation study of action representations.} Action Tokens denotes the number of tokens stored over the longest episode, and Interpretable indicates whether tokens can be decoded back into actions. Raw Actions requires 50$\times$ more tokens, whereas MLP and w/o $\mathcal{L}_{\text{rec}}$ lose interpretability and degrade on RoboMME. In contrast, SnapAct achieves strong performance on both benchmarks with efficiency and interpretability.}
\label{table:supp_actrep}
\resizebox{\linewidth}{!}{
\setlength{\aboverulesep}{0pt}\setlength{\belowrulesep}{0pt}\renewcommand{\arraystretch}{1.3}
\begin{tabular}{l c cc cc}
\toprule
\multirow{2}{*}{Action Representation} & \multirow{2}{*}{Interpretable} & \multicolumn{2}{c}{LIBERO-Mem} & \multicolumn{2}{c}{RoboMME} \\
\cmidrule(lr){3-4}\cmidrule(lr){5-6}
& & Action Tokens $\downarrow$ & SR (\%) $\uparrow$ & Action Tokens $\downarrow$ & SR (\%) $\uparrow$ \\
\midrule
Raw Actions & $\checkmark$ & 650 & 38.7 & 2,450 & 20.0 \\
MLP & $\times$ & 13 & 37.0 & 49 & 17.3 \\
w/o $\mathcal{L}_{\text{rec}}$ & $\times$ & 13 & 44.5 & 49 & 15.3 \\
\midrule
\rowcolor{ours} \textbf{SnapAct (Ours)} & $\checkmark$ & 13 & 44.0 & 49 & 18.8 \\
\bottomrule
\end{tabular}
}

%% file: figures/supp_hq.tex
  \centering
  \includegraphics[width=\linewidth]{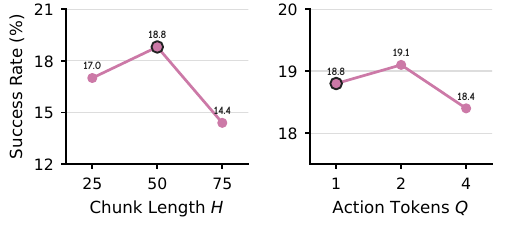}
  \caption{\textbf{Ablation study of chunk length and action summary tokens on RoboMME.} Success rate across chunk lengths $H$ (left) and action tokens per chunk $Q$ (right), where larger markers denote our default configuration ($H = 50, Q = 1$).}
  \label{fig:supp_hq}